%% file: arxiv_google.tex
\PassOptionsToPackage{hyphens}{url}
\documentclass[10pt, a4paper, twocolumn, copyright, google]{google}
\usepackage[numbers, sort&compress]{natbib}
\usepackage{amsmath,amssymb,amsfonts,amsthm}
\usepackage{booktabs}
\usepackage{array}
\usepackage{xcolor}
\usepackage{graphicx}
\usepackage{microtype}
\usepackage{tikz}
\usetikzlibrary{arrows.meta}
\usepackage{stfloats}
\usepackage{etoolbox}

\input{shared_preamble}

\begin{document}

\title{LePallas: Lean-Assisted Formal Verification of TPU Pallas Kernels}
\author[*,1]{Tianle Liu}
\author[*,1]{Zeyu Wang}
\author[1]{Sihan Liu}
\author[1]{Yiheng Duan}
\author[1]{Chuan He}
\author[1]{Liang Liu}
\affil[*]{Equal contributions}
\affil[1]{Google, Mountain View, CA, USA}
\correspondingauthor{tianleliu@google.com, xavierzeyuwang@google.com, liusih@google.com,
  yhduan@google.com, hec@google.com, liangliu@google.com}
\uselogo{}

\begin{abstract}
\input{abstract}
\end{abstract}

\maketitle

\input{body}

\end{document}

%% file: shared_preamble.tex
\definecolor{lpBlue}{HTML}{0B57D0}
\definecolor{lpBlueDark}{HTML}{083A8C}
\definecolor{lpBlueFill}{HTML}{EEF4FD}
\definecolor{lpGuardFill}{HTML}{F4F7FC}
\definecolor{lpSlate}{HTML}{334155}
\definecolor{lpSlateFill}{HTML}{F8FAFC}
\definecolor{lpRed}{HTML}{B91C1C}
\definecolor{lpRedFill}{HTML}{FEF2F2}
\definecolor{lpAmber}{HTML}{92400E}
\definecolor{lpAmberFill}{HTML}{FEF3C7}

\newsavebox{\tblbox}
\makeatletter
\AtBeginEnvironment{table*}{%
  \let\lp@usebox\usebox
  \renewcommand{\usebox}[1]{%
    \ifdim\wd#1>\linewidth
      \sbox#1{\resizebox{\linewidth}{!}{\lp@usebox{#1}}}%
    \fi
    \lp@usebox{#1}}}
\AtBeginEnvironment{table}{%
  \let\lp@usebox\usebox
  \renewcommand{\usebox}[1]{%
    \ifdim\wd#1>\linewidth
      \sbox#1{\resizebox{\linewidth}{!}{\lp@usebox{#1}}}%
    \fi
    \lp@usebox{#1}}}
\makeatother

\newtheorem{theorem}{Theorem}

\newcommand{\ulp}{\operatorname{ulp}}
\newcommand{\rneFtz}{\operatorname{rne}_{\mathrm{ftz}}}

%% file: abstract.tex
While custom TPU Pallas kernels are widely deployed to drive the performance of large-scale machine learning workloads, they are vulnerable to subtle defects in block tiling, output-block revisits, asynchronous Direct Memory Access (DMA) synchronization, or discrepancies with JAX references. We present LePallas, a Lean~4 formal verification framework that verifies TPU Pallas kernels against these defects directly on their Mosaic MLIR through two complementary workflows. First, for standalone execution safety, LePallas parses the lowered IR into an AST and proves, against a Lean~4 \emph{execution model} of TPU grids, VMEM memory, and asynchronous DMA, that the kernel respects tiling and on-chip memory rules and that its DMA transfers are race-free. Second, for functional equivalence against a JAX reference, LePallas encodes the kernel's Mosaic MLIR and the reference program through two independent translators into a common Lean~4 \emph{value model}, and proves that they agree functionally and numerically. For the execution safety workflow, across 202 open source TPU Pallas kernels supported, the framework certifies the reliability of 138 kernel implementations. Among the 64 kernels without LePallas's certification, 26 are confirmed to have violations. For the JAX equivalence workflow, across 240 open source TPU Pallas kernels supported, the framework certifies the reliability of 155 kernel implementations. Among the 85 kernels without LePallas's certification, 39 are confirmed to have violations.

%% file: body.tex
\section{Introduction}

Custom TPU Pallas kernels~\cite{pallas2024} power key operations in modern machine learning, including FlashAttention~\cite{dao2022flashattention}, Mixture-of-Experts (MoE) grouped matrix multiplication~\cite{gale2023megablocks,shazeer2017moe}, and low-precision quantization~\cite{abdolrashidi2021aqt,qwix2024,wang2026efficient}.
Yet, verifying these kernels remains hard: manual inspection easily misses subtle bugs while unit tests exercise only a small fraction of inputs and schedules. 
Agentic kernel development~\cite{ouyang2025kernelbench,tschand2026jaxbench} makes the problem worse by generating and modifying kernels far faster than engineers can audit them. 
LLM-based reviews are costly, nondeterministic, and still approve flawed code.
Without formal guarantees, deployed kernels expose training and inference to core halts and silent corruption from out-of-bounds tile accesses, DMA races, padding leaks, wrong backward gradients, and precision loss.

Formal verification can rule out these bugs across all valid inputs and execution schedules. For GPUs, prior work ranges from static race checkers such as GPUVerify~\cite{gpuverify2012} and deductive verifiers such as ProofWright~\cite{chatterjee2025proofwright} to recent machine-checked proofs in Lean~4~\cite{demoura2021lean4,browne2026proving,lark2026,koska2026ptx,qiang2026tensorlean}. However, GPU verification frameworks do not transfer to TPU Pallas kernels because they target a different execution contract. Most GPU verifiers assume SIMT threads running one kernel body in parallel over shared memory with barrier synchronization. A TPU Pallas kernel instead steps sequentially across a per-core tile grid: user-written index maps guide compiler-managed transfers between off-chip memory and uninitialized scratchpad memory, output tiles preserve state only across consecutive steps, and explicit asynchronous DMAs synchronize solely through counting semaphores~\cite{pallas2024,jouppi2023tpuv4}. Beyond execution safety, exact-arithmetic equivalence proofs miss silent TPU precision loss: systolic matrix units (MXUs) round \texttt{fp32} operands to \texttt{bf16} by default, while narrowing casts and \texttt{bf16} accumulators on the vector unit (VPU) truncate intermediate values.

To address these TPU-specific challenges, we present LePallas, the first formal verification framework for TPU Pallas kernels relying on only the core library of Lean~4 with zero custom axioms. 
Its design rests on two core ideas.

First, \emph{faithful and isolated IR translation}. 
Instead of manual rewrites or nondeterministic LLM translation, LePallas deterministically encodes a kernel's Mosaic MLIR~\cite{lattner2021mlir} into read-only Lean~4 definitions. 
The reference JAX~\cite{jax2018} program is translated along a strictly separate path so that the Pallas kernel translation never 
copies its reference.
Differential tests against JAX interpret mode keep both paths faithful.
Second, \emph{hardware-faithful semantics over a tensor memory model}. Rather than treating a kernel as an idealized array function, LePallas proves properties directly over the lowered kernel's tiled memory layouts, in-place scratchpad updates, asynchronous DMA transfers, and mixed-precision value flow.

More concretely, LePallas separates verification into two complementary workflows: standalone execution safety of the lowered IR, and precision-aware functional equivalence with respect to the JAX reference.

\paragraph{Execution safety.} The first workflow checks whether a lowered kernel IR executes safely on TPU hardware on its own.
In Lean~4, it verifies single-chip tiling, VMEM initialization, revisit-free outputs, parallel write disjointness, and race-free asynchronous DMA.
Whenever a kernel violates these contracts, LePallas reports the failing coordinates or hazard, which can be used to produce executable counterexamples for confirmed defects.

\paragraph{Equivalence against JAX and precision safety.} 
The second workflow certifies equivalence between the Pallas kernel and its JAX reference program. 
Building on top of our isolated kernel and reference translations, the workflow 
proves exact algebraic equivalence over 
value domains including extended rationals, integers, Booleans, and 32-bit bit-vectors.
Notably, this exact model abstracts floating-point casts as identities and ignores rounding. 
To catch subtle numerical bugs caused by casting and finite-precision arithmetic, LePallas pairs it with a Lean-checked cross-IR precision audit that flags matmul precision, narrowing casts, and reduction accumulators that lose precision relative to the reference.

We evaluate LePallas across 242 supported open-source TPU kernels (202 in execution safety, 240 in equivalence and precision, and 200 in both) from JAX Pallas~\cite{jax2018}, MaxText~\cite{maxtext}, Tokamax~\cite{tokamax}, Qwix~\cite{qwix2024}, JAXBench~\cite{tschand2026jaxbench}, and vLLM tpu-inference~\cite{kwon2023vllm,tpuinference}. 
LePallas proves execution safety on 138 kernels, proves equivalence and precision on 155, and certifies 123 under both workflows. Across both workflows, 51 distinct kernels exhibit confirmed violations: 39 in Workflow~2, 26 in Workflow~1, and 14 flagged by both.

These findings also highlight why each check is necessary: 
reference-equivalence checking exposes trailing-block truncation and decay-clamping errors, 
execution-safety checks catch tiling and DMA hazards, and the precision audit catches softmax maximum truncation that \emph{exact rational equivalence} misses.

We summarize our main contributions as follows:
\begin{itemize}
\item \textbf{Isolated encoding of TPU Pallas kernels and JAX references.}
    We build separate deterministic translators that convert Mosaic MLIR and JAX reference programs into a shared Lean~4 tensor and memory model, keeping the kernel definition independent of the specification.
\item \textbf{Compositional equivalence proofs with precision safeguards.}
    We construct deterministic proof generators that certify coordinate-level functional equivalence within the shared Lean~4 semantics, paired with a reflection-checked mixed-precision gate inside every proof goal to catch narrowing and truncation bugs missed by exact-rational equivalence.
\item \textbf{Execution-safety verification.}
    We verify single-chip tiling, VMEM bounds and initialization, and asynchronous DMA synchronization and race freedom directly over the AST parsed from lowered Mosaic MLIRs.
\item \textbf{Open-source evaluation.}
We evaluate LePallas end to end across 242 supported public TPU kernels from 6 production libraries (202 for execution safety, 240 for equivalence and precision), certifying 123 under both workflows and uncovering 51 distinct kernels with confirmed violations (39 in Workflow~2, 26 in Workflow~1, and 14 flagged by both) across execution safety, arithmetic and numerical equivalence.
\end{itemize}

\section{Background and TPU Pallas Execution Model}
\label{sec:background}

A TPU stores tensors in off-chip high-bandwidth memory (HBM), processes tiles in on-chip vector memory (VMEM), and holds integer metadata in scalar memory (SMEM). 
Below, we first introduce the grids, scalar metadata, index maps, and asynchronous DMA primitives that govern the Pallas execution model, and then illustrate the five unchecked execution contracts whose violation can cause silent corruption or core halts.

\subsection{Tiling Primitives and Asynchronous DMA}
TPU Pallas kernels move data between HBM and VMEM through two mechanisms: compiler-managed tiling and explicit asynchronous DMA.

\noindent \textbf{Compiler-managed tiling.} Once the compiler lowers a Pallas kernel to Mosaic MLIR, three primitives govern its implicit memory accesses:
\begin{itemize}
\item \textbf{Iteration grid ($G$).} The kernel body executes once per grid point $g \in G = \prod_{r=0}^{d-1}\{0, \dots, n_r - 1\}$. Each grid axis is annotated as either \texttt{parallel} or \texttt{arbitrary}: iterations along a \texttt{parallel} axis may execute in any order and be partitioned across both cores on a dual-core TPU, whereas iterations along an \texttt{arbitrary} axis execute sequentially.
    \item \textbf{Prefetched SMEM scalars ($s$).} Before grid execution begins, the kernel can prefetch integer metadata $s = (s_0, \dots, s_{p-1})$ into SMEM. For example, in attention kernels, these scalars hold sequence lengths (counting non-padding tokens) or page-table entries (mapping logical KV-cache pages to HBM locations). 
    Verification assumes these scalars lie in a caller-declared domain $\mathcal{D} = \prod_{k=0}^{p-1}[\ell_k, u_k] \cap \mathbb{Z}^p$ and checks safety across every value in~$\mathcal{D}$.
    \item \textbf{Block index maps ($f_a$).} For each rank-$r_a$ operand $a$, the block-count vector $N_a \in \mathbb{N}^{r_a}$ specifies the number of tiles along each dimension. Given a grid point $g$ and SMEM scalars $s$, the index map $f_a \colon G \times \mathcal{D} \to \mathbb{Z}^{r_a}$ computes the target tile index. 
    In particular, in the lowered Mosaic MLIR, each index map appears as a standalone integer function, separate from the kernel's compute body.
\end{itemize}

\noindent \textbf{Explicit asynchronous DMA.} Beyond compiler-managed tiling, kernels can also initiate asynchronous DMA transfers explicitly to overlap data movement with computation~\cite{pallas2024}. Each completed transfer adds its size in bytes to a semaphore. To synchronize, the kernel waits until the counter reaches the requested byte count and consumes that amount.

\begin{table}[t]
\centering
\caption{Verification Abstractions for GPU vs.\ TPU Pallas Kernels}
\label{tab:gpu_vs_tpu}
\setlength{\tabcolsep}{3.6pt}
\renewcommand{\arraystretch}{0.96}
\footnotesize
\begin{tabular}{@{}>{\raggedright\arraybackslash}p{1.70cm}>{\raggedright\arraybackslash}p{2.50cm}>{\raggedright\arraybackslash}p{3.30cm}@{}}
\toprule
\textbf{Dimension} & \textbf{GPU Models} & \textbf{TPU Pallas (LePallas)} \\
\midrule
Target IR & CUDA, Triton, PTX & Pre-codegen Mosaic MLIR, StableHLO \\
Parallelism & SIMT threads, warps & Grid of \texttt{parallel} and \texttt{arbitrary} axes \\
Memory & Shared memory, caches & Uncleared VMEM, write-only revisits \\
Sync.\ model & Thread-block barriers & Async DMA, byte-counting semaphores \\
Numerics & IEEE~754 arithmetic & Mixed-precision MXU, narrowing casts \\
Front-end TCB & External parser / LLM & Isolated IR translators \\
\bottomrule
\end{tabular}
\end{table}

\subsection{Unchecked Execution Contracts in TPU Pallas}
Table~\ref{tab:gpu_vs_tpu} contrasts TPU Pallas with the SIMT thread-and-barrier abstractions targeted by most GPU verifiers. 
Many violations on these execution primitives escape runtime checks, turning broken assumptions into silent corruption or latent core halts.
Execution safety therefore rests on five structural contracts:
\begin{enumerate}
    \item \textbf{Index-map bounds and coverage.} Each block index map $f_a$ maps a grid point and SMEM metadata to tile coordinates. A corner-case scalar can push a tile index outside $[0, N_a)$ or read past an SMEM table, halting the core or accessing neighboring memory without error, while an incomplete map drops tail blocks and leaves part of the output unwritten.
    \item \textbf{VMEM initialization.} TPU hardware never zeros on-chip VMEM between grid steps or kernel launches. If a conditional branch skips writing an output tile, Mosaic still flushes that buffer to HBM, leaking stale scratchpad values.
    \item \textbf{No output-block revisits.} An \emph{unaliased} output shares no storage with any input, so Mosaic keeps its active tile resident in VMEM across consecutive steps that target it. If a sequential loop moves to another tile and later revisits the first, Mosaic treats the output as write-only and never reloads it from HBM, discarding earlier updates.
    \item \textbf{Parallel write disjointness.} Iterations along a \texttt{parallel} axis may run in any order and across both cores of a dual-core chip. When distinct grid points store to the same output tile or SMEM location, their unsynchronized writes collide, so the final value depends on execution order.
    \item \textbf{Asynchronous DMA synchronization.} DMA semaphores count completed bytes instead of transfer identity. Reading or overwriting a buffer before its semaphore drains races with the active transfer. Even with a wait in place, two equal-sized copies sharing one semaphore can finish out of order, letting the kernel proceed while the intended copy is still in flight. Likewise, a zero-trip loop can leave a prefetched transfer unawaited.
\end{enumerate}

Unit tests sample only fixed shapes and schedules, leaving violations of these five contracts to surface on unseen metadata or DMA timings. Ruling out such failures across the full grid $G$, metadata range $\mathcal{D}$, and execution schedules, alongside arithmetic and precision bugs in memory-safe kernels, motivates the framework we introduce next.

\section{Overview and Trusted Computing Base}
\label{sec:overview}

\begin{figure*}[t]
\centering
\resizebox{0.84\textwidth}{!}{%
\begin{tikzpicture}[
  x=1cm, y=0.92cm,
  >=Stealth,
  font=\rmfamily\footnotesize,
  arr/.style={->, line width=0.85pt, draw=lpBlueDark, shorten >=1.5pt},
  arrFail/.style={->, line width=0.72pt, densely dashed, draw=lpSlate, shorten >=1.5pt},
  boxCore/.style={draw=lpBlue, line width=0.95pt, rounded corners=2.2pt,
                  fill=white, text=lpBlueDark, align=center, inner xsep=4pt, inner ysep=2.4pt},
  boxInput/.style={draw=lpSlate, line width=0.7pt, rounded corners=2.2pt,
                   fill=lpSlateFill, text=lpSlate, align=center, inner xsep=3.5pt, inner ysep=2.2pt},
  boxFront/.style={draw=lpBlueDark, dashed, line width=0.8pt, rounded corners=2.2pt,
                   fill=white, text=lpBlueDark, align=center, inner xsep=4pt, inner ysep=2.2pt},
  boxUntrust/.style={draw=lpSlate, dotted, line width=0.85pt, rounded corners=2.2pt,
                     fill=white, text=lpSlate, align=center, inner xsep=4pt, inner ysep=2.2pt},
  hdr/.style={font=\rmfamily\bfseries\footnotesize, text=lpBlueDark, align=center},
  lane/.style={font=\rmfamily\bfseries\itshape\scriptsize, text=lpBlueDark, anchor=west}
]
\def\sub{\scriptsize}

\node[hdr, text=lpSlate] at (1.30, 6.15) {Lowered Inputs};
\node[hdr] at (5.35, 6.15) {Front End};
\node[hdr] at (10.35, 6.15) {Lean~4 Proof Generation};
\node[hdr] at (14.15, 6.15) {Audit};
\node[hdr] at (16.85, 6.15) {Verdicts};

\draw[densely dotted, lpBlue!65, line width=0.75pt] (2.75, 0.25) -- (2.75, 5.80);
\node[rotate=90, scale=0.88, font=\rmfamily\bfseries\scriptsize, text=lpBlue, fill=white, inner xsep=1.5pt]
  at (2.75, 2.15) {IR Boundary};

\draw[draw=lpBlueDark, dashed, line width=0.75pt, rounded corners=2.5pt, fill=lpGuardFill]
  (3.25, 0.45) rectangle (7.45, 2.80);
\draw[draw=lpSlate!60, densely dotted, line width=0.8pt, rounded corners=2.5pt, fill=lpSlateFill]
  (8.22, 0.70) rectangle (12.48, 5.80);
\draw[draw=lpBlue, line width=1.0pt, rounded corners=2.5pt, fill=lpBlueFill]
  (13.05, 1.35) rectangle (15.25, 5.80);

\draw[lpSlate!45, densely dashed, line width=0.6pt] (3.10, 3.25) -- (12.62, 3.25);
\node[lane] at (3.15, 5.55) {Workflow 1: execution safety};
\node[lane] at (3.15, 3.02) {Workflow 2: equivalence against JAX};

\node[boxInput, minimum width=2.35cm] (mlir) at (1.30, 3.25)
  {\textbf{\color{lpBlueDark}Mosaic MLIR}\\{\sub lowered once}\\{\sub + StableHLO}};
\node[boxInput, minimum width=2.35cm] (jax) at (1.30, 1.00)
  {\textbf{\color{lpBlueDark}Reference JAX}\\{\sub \texttt{ClosedJaxpr}}};

\node[boxInput, minimum width=2.35cm] (contract) at (1.30, 4.95)
  {\textbf{\color{lpBlueDark}Caller Contracts}\\{\sub scalar ranges}};

\node[boxUntrust, minimum width=3.80cm] (analyzer) at (5.35, 3.85)
  {\textbf{Parser}\\{\sub MLIR $\to$ AST}};

\node[boxFront, minimum width=3.80cm] (kerntr) at (5.35, 2.25)
  {\textbf{Kernel Translator}\\{\sub MLIR $\to$ kernel model $K$}};
\draw[dotted, lpSlate!85, line width=0.55pt] (3.45, 1.62) -- (7.25, 1.62);
\node[fill=lpGuardFill, font=\rmfamily\itshape\scriptsize, text=lpSlate, inner xsep=4pt, inner ysep=0.5pt]
  at (5.35, 1.62) {isolated paths};
\node[boxFront, minimum width=3.80cm] (spectr) at (5.35, 1.00)
  {\textbf{JAX Translator}\\{\sub Jaxpr $\to$ reference model $S$}};

\node[boxUntrust, minimum width=3.88cm] (safety) at (10.35, 4.45)
  {\textbf{Execution Safety}\\\textbf{Proof Generator}\\
   {\sub goal: safe on TPU exec.\ model}\\{\sub bounds, init., races, async DMA}\\
   {\sub \emph{how:} sound deciders + \texttt{decide}}};
\node[boxUntrust, minimum width=3.88cm] (equivlean) at (10.35, 1.85)
  {\textbf{Functional Equivalence}\\\textbf{Proof Generator}\\
   {\sub goal: $\forall x,\, K(x) = S(x)$ + prec.\ check}\\{\sub \emph{how:} unfold $K$, $S$, rewrite folds,}\\
   {\sub close via tactic rewriting}};

\node[boxCore, minimum width=1.86cm, minimum height=3.3cm] (aud) at (14.15, 3.40)
  {\textbf{Kernel}\\\textbf{Replay}\\[4pt]{\sub full terms}\\{\sub 3 std.\ axioms}};

\node[draw=lpBlue, line width=0.95pt, rounded corners=2.2pt, fill=lpBlueFill,
      minimum width=2.22cm, align=center, text=lpBlueDark, inner ysep=2.6pt]
  (vcert) at (16.85, 4.40) {\textbf{Verified}\\{\sub safety $\land$ equiv.}};
\node[draw=lpSlate, dotted, line width=0.8pt, rounded corners=2.2pt, fill=white,
      minimum width=2.22cm, align=center, text=lpSlate, inner ysep=2.6pt]
  (vunsup) at (16.85, 2.40) {\textbf{Not Verified}\\{\sub unsupported or}\\{\sub proof not found}};

\draw[line width=0.85pt, draw=lpBlueDark] (mlir.east) -- (3.00, 3.25);
\fill[lpBlueDark] (3.00, 3.25) circle (1.2pt);
\draw[arr] (3.00, 3.25) |- (analyzer.west);
\draw[arr] (3.00, 3.25) |- (kerntr.west);
\draw[arr] (jax.east) -- (spectr.west);
\draw[arr] (contract.east) -- (safety.west |- contract.east);

\draw[arr] (analyzer.east) -- node[above, font=\rmfamily\itshape\scriptsize, text=lpSlate, inner sep=1.5pt] {AST} (safety.west |- analyzer.east);

\draw[arr] (kerntr.east) -- (equivlean.west |- kerntr.east);
\draw[arr] (spectr.east) -- (7.72, 1.00) |- ([yshift=-3pt]equivlean.west);

\draw[arr] (safety.east) -- (aud.west |- safety.east);
\draw[arr] (equivlean.east) -- (aud.west |- equivlean.east);

\draw[line width=0.85pt, draw=lpBlueDark] (aud.east) -- (15.50, 3.40);
\fill[lpBlueDark] (15.50, 3.40) circle (1.2pt);
\draw[arr] (15.50, 3.40) |- (vcert.west);
\draw[arrFail] (15.50, 3.40) |- ([yshift=4pt]vunsup.west);

\draw[arrFail] (5.35, 0.45) -- (5.35, -0.05) -- (16.85, -0.05) -- (vunsup.south);
\draw[lpSlate, densely dashed, line width=0.72pt] (equivlean.south) -- (10.35, -0.05);
\fill[lpSlate] (10.35, -0.05) circle (1.2pt);
\draw[lpSlate, densely dashed, line width=0.72pt] (safety.east |- {(0, 3.95)}) -- (12.66, 3.95) -- (12.66, -0.05);
\fill[lpSlate] (12.66, -0.05) circle (1.2pt);
\node[font=\rmfamily\itshape\scriptsize, text=lpSlate]
  at (11.10, -0.27) {a workflow stops on unsupported ops, a failed check, or no proof found};

\draw[lpSlate!30, line width=0.4pt] (0.20, -0.47) -- (17.90, -0.47);
\draw[solid, lpBlue, line width=0.95pt, fill=lpBlueFill] (0.75, -0.75) rectangle (1.20, -0.55);
\node[anchor=west, font=\rmfamily\scriptsize, text=lpSlate] at (1.32, -0.65) {Lean~4 kernel \& proof replay};
\draw[dashed, lpBlueDark, line width=0.8pt, fill=lpGuardFill] (6.80, -0.75) rectangle (7.25, -0.55);
\node[anchor=west, font=\rmfamily\scriptsize, text=lpSlate] at (7.37, -0.65) {Trusted: Part of TCB};
\draw[dotted, lpSlate, line width=0.85pt, fill=white] (12.80, -0.75) rectangle (13.25, -0.55);
\node[anchor=west, font=\rmfamily\scriptsize, text=lpSlate] at (13.37, -0.65) {Outside TCB: output is checked by Lean~4 afterwards.};
\end{tikzpicture}}
\caption{LePallas verifies Pallas kernels at the pre-codegen Mosaic MLIR boundary.
Workflow~1 parses the IR into an AST and proves execution safety in Lean~4 against a TPU execution model.
Workflow~2 translates the kernel and its JAX reference along isolated paths into $K$ and $S$ to prove functional equivalence and precision safety.
Both proof generators sit outside the TCB, and the replay checker verifies every proof in a new Lean~4 process under three standard axioms.
Workflow~1 also proves contract violations in Lean~4, and failing kernels proceed to the runtime counterexample pipeline in Section~\ref{sec:refutation}.
}
\label{fig:arch}
\end{figure*}

\subsection{Mosaic MLIR and Two Workflows}
LePallas verifies kernels at the Mosaic MLIR level inside the StableHLO~\cite{stablehlo} wrapper, directly before backend code generation (Fig.~\ref{fig:arch}).
At this level, LePallas verifies kernels in two complementary workflows:
\begin{itemize}
    \item \textbf{Execution Safety.} Workflow~1 encodes the five execution contracts from Section~\ref{sec:background} as Lean~4 predicates over the parsed AST of the Mosaic MLIR. Using proof by reflection, it proves that a kernel obeys all five across every grid point, every value in $\mathcal{D}$, and asynchronous DMA completion order. 
    When Lean~4 emits a refutation proof in this workflow, it certifies a concrete contract violation (Section~\ref{sec:safety}).
    \item \textbf{Functional Equivalence and Precision.} Workflow~2 runs two separate translators: one encodes the Mosaic MLIR as a Lean~4 function~$K$ (Section~\ref{sec:mosaic_to_lean}), and the other encodes the JAX reference (\texttt{ClosedJaxpr}) as~$S$ (Section~\ref{sec:jax_to_lean}). 
    Lean~4 then proves $K(x) = S(x)$ for all input tensors~$x$ of the checked shapes (Section~\ref{sec:proving_equiv}). Alongside equivalence, a precision gate verifies by reflection in Lean~4 that the kernel preserves the reference's operand and accumulator precision (Section~\ref{sec:precision_gate}).
\end{itemize}

\begin{figure*}[t]
\centering
\resizebox{\textwidth}{!}{%
\begin{tikzpicture}[
  x=1cm, y=1cm, >=Stealth,
  panel/.style={draw=black!70, line width=0.7pt, rounded corners=2pt, fill=white, inner sep=0pt},
  phdr/.style={font=\rmfamily\bfseries\scriptsize, text=black, anchor=west},
  code/.style={font=\ttfamily\fontsize{6.6}{7.8}\selectfont, text=black, align=left, anchor=north west, inner sep=4pt}
]
\draw[panel] (0.0, 0.0) rectangle (6.05, 4.45);
\fill[black!6] (0.0, 4.03) rectangle (6.05, 4.45);
\draw[black!40, line width=0.45pt] (0.0, 4.03) -- (6.05, 4.03);
\node[phdr] at (0.14, 4.24) {a \hspace{1.5pt} Pallas source (\texttt{matmul\_kernel})};
\node[code] at (0.06, 3.96) {%
\# grid=(1,1,2): (par, par, arbitrary)\\
\# maps: x$\to$(i,k), y$\to$(k,j), o$\to$(i,j)\\
def matmul\_kernel(x, y, o, acc):\\
\hspace*{0.7em}@pl.when(pl.program\_id(2) == 0)\\
\hspace*{0.7em}def init():\\
\hspace*{1.4em}acc[...] = jnp.zeros\_like(acc)\\
\hspace*{0.7em}acc[...] = acc[...] + jnp.dot(x[...],\\
\hspace*{1.4em}y[...], preferred\_element\_type=f32)\\
\hspace*{0.7em}o[...] = acc[...].astype(o.dtype)\\[6pt]
{\rmfamily\scriptsize\color{black!70}Inputs $x\,[8{\times}256]$, $y\,[256{\times}128]$, $o\,[8{\times}128]$ \texttt{bf16},}\\
{\rmfamily\scriptsize\color{black!70}scratch \texttt{acc} $[8{\times}128]$ \texttt{fp32} in VMEM.}
};

\draw[->, black!75, line width=0.8pt] (6.12, 2.22) -- (6.43, 2.22);

\draw[panel] (6.50, 0.0) rectangle (13.05, 4.45);
\fill[black!6] (6.50, 4.03) rectangle (13.05, 4.45);
\draw[black!40, line width=0.45pt] (6.50, 4.03) -- (13.05, 4.03);
\node[phdr] at (6.64, 4.24) {b \hspace{1.5pt} Lowered Mosaic MLIR (trimmed)};
\node[code] at (6.56, 3.96) {%
func.func @matmul\_kernel(\%i,\%j,\%k: i32,\\
\hspace*{0.6em}\%x: memref<8x128xbf16, vmem>,\\
\hspace*{0.6em}\%y: memref<128x128xbf16, vmem>,\\
\hspace*{0.6em}\%o: memref<8x128xbf16, vmem>,\\
\hspace*{0.6em}\%acc: memref<8x128xf32, vmem>)\\
\hspace*{0.6em}attrs \{iteration\_bounds=[1,1,2], ...\} \{\\
\hspace*{0.6em}scf.if (\%k == 0) \{ vector\_store \%acc, 0 \}\\
\hspace*{0.6em}\%m = tpu.matmul \%x,\%y,0 -> <8x128xf32>\\
\hspace*{0.6em}\%s = arith.addf \%acc, \%m : <8x128xf32>\\
\hspace*{0.6em}\%r = arith.truncf \%s -> <8x128xbf16>\\
\hspace*{0.6em}tpu.vector\_store \%o, \%r \}\\
func.func @transform\_2(\%i,\%j,\%k) -> (\%i,\%j)
};

\draw[->, black!75, line width=0.8pt] (13.12, 2.22) -- (13.43, 2.22);

\draw[panel] (13.50, 0.0) rectangle (20.15, 4.45);
\fill[black!6] (13.50, 4.03) rectangle (20.15, 4.45);
\draw[black!40, line width=0.45pt] (13.50, 4.03) -- (20.15, 4.03);
\node[phdr] at (13.64, 4.24) {c \hspace{1.5pt} Lean~4 theorems checked (Workflows~1 \& 2)};
\node[code] at (13.56, 3.96) {%
-{-} Workflow 1: Execution Safety\\
theorem safety\_ok : StructuralSafe rawMlir\\
\hspace*{0.6em}\{ chip := v6e, shapes :=\\
\hspace*{1.2em}([[8,256],[256,128]], [[8,128]]) \} :=\\
\hspace*{0.6em}structuralSafe\_sound (by decide +kernel)\\
theorem no\_revisit : OutputsNoRevisit\\
\hspace*{0.6em}(parse rawMlir) [2] := by decide +kernel\\[4pt]
-{-} Workflow 2: Equivalence \& Precision\\
theorem equiv\_ok (x : Tensor [8,256] Rat)\\
\hspace*{0.6em}(y : Tensor [256,128] Rat) : K x y = S x y\\
\hspace*{0.6em}:= by ... -{-} inverse-index + tile fold\\
theorem prec\_ok :\\
\hspace*{0.6em}checkPrec rec = true := by decide
};
\end{tikzpicture}}
\caption{
Running example on a public JAX Pallas tiled matrix multiplication (\texttt{matmul\_kernel}). Panel~a shows the kernel body and index maps. Panel~b shows key lowered Mosaic MLIR ops (omitting trivial loads and layout casts) and output map \texttt{@transform\_2}. Panel~c shows the trimmed Lean~4 theorems checked by Workflows~1 and~2 (omitting default contract fields and internal namespaces).
}
\label{fig:example}
\end{figure*}

\noindent\textbf{Running example.} Figure~\ref{fig:example} traces a public JAX Pallas tiled matrix multiplication (\texttt{matmul\_kernel}) that multiplies two \texttt{bf16} matrices in two reduction steps over a $2$-tile reduction grid while keeping the intermediate accumulator in \texttt{fp32} VMEM. Workflow~1 verifies Contracts~1--4 by reflection, checking index bounds and output coverage against the enclosing shapes, VMEM capacity and output writes, revisit freedom on the output map, and parallel write disjointness (Contract~5 holds vacuously with no explicit DMA). Workflow~2 translates the MLIR into~$K$ and \texttt{jnp.dot} into~$S$, proves $K(x, y) = S(x, y)$ over exact rationals across both reduction tiles, and checks by reflection that accumulation stays in \texttt{fp32} with narrowing to \texttt{bf16} only at exit.

\subsection{Trusted Computing Base}
LePallas's trusted computing base (TCB) consists of Lean~4's type-checking kernel under its three standard axioms (\texttt{propext}, \texttt{Classical.choice}, \texttt{Quot.sound}), the replay checker, our Mosaic execution model and value model, and each target program's theorem statement. It also includes the Mosaic MLIR, JAX reference, and outer-wrapper translators, together with the precision extractor. Proof libraries, tactic planners, and the Python MLIR parser stay outside the TCB, because a new Lean~4 process replays every finished proof and validates the parsed IR. Differential testing against JAX interpret mode further validates the translators. Each certificate holds for the concrete tensor shapes and block sizes in the checked IR under the declared scalar ranges~$\mathcal{D}$ and precision requirements. Because verification stops before backend code generation, downstream compiler passes remain in the TCB for compiled execution (Section~\ref{sec:eval_cost}).

\section{Execution Safety Verification}
\label{sec:safety}

Workflow~1 proves the five execution contracts from Section~\ref{sec:background} by reflection inside Lean~4's kernel, covering all grid points, caller-declared scalar values in~$\mathcal{D}$, and asynchronous DMA completion orders. On faulty kernels, it also produces formal refutations. Section~\ref{sec:safety_checkers} presents each predicate and sound checker, and Section~\ref{sec:safety_trust} covers MLIR parsing and proof replay.

\subsection{Execution Contracts as Lean Predicates}
\label{sec:safety_checkers}

\begin{figure*}[t]
\centering
\resizebox{0.86\textwidth}{!}{%
\begin{tikzpicture}[
  x=1cm, y=0.95cm, >=Stealth,
  font=\rmfamily\footnotesize,
  stepbox/.style={draw=lpBlueDark, line width=0.75pt, rounded corners=2pt, fill=white,
                  text=lpBlueDark, align=center, inner xsep=3.5pt, inner ysep=2.4pt},
  badbox/.style={draw=lpRed, line width=0.8pt, rounded corners=2pt, fill=lpRedFill,
                 text=lpRed, align=center, inner xsep=3.5pt, inner ysep=2.4pt},
  okbox/.style={draw=lpBlue, line width=0.85pt, rounded corners=2pt, fill=lpBlueFill,
                text=lpBlueDark, align=center, inner xsep=3.5pt, inner ysep=2.4pt},
  fsm/.style={draw=lpBlueDark, line width=0.85pt, rounded corners=3pt, fill=lpBlueFill,
              text=lpBlueDark, align=center, inner xsep=5pt, inner ysep=2.4pt, minimum width=1.60cm},
  donebox/.style={draw=lpBlue, double, line width=0.85pt, rounded corners=3pt, fill=white,
                  text=lpBlueDark, align=center, inner xsep=5pt, inner ysep=2.4pt, minimum width=1.45cm},
]
\def\sm{\scriptsize}

\draw[lpSlate!35, line width=0.6pt, rounded corners=2.5pt, fill=lpSlateFill] (0.0, 0.0) rectangle (9.05, 3.20);
\node[anchor=west, font=\rmfamily\bfseries\footnotesize, text=lpBlueDark] at (0.24, 2.88)
  {a \hspace{2pt} Out-of-order DMA: partial wait vs.\ drain wait};

\node[stepbox, minimum width=1.90cm] (s0) at (1.35, 2.02) {\sm\texttt{start} $d_0 \to A$\\{\sm\color{lpSlate}issued $= 1$}};
\node[stepbox, minimum width=1.90cm] (s1) at (3.90, 2.02) {\sm\texttt{start} $d_1 \to B$\\{\sm\color{lpSlate}issued $= 2$}};
\node[badbox, minimum width=2.55cm] (ooo) at (7.00, 2.02) {\sm\textbf{$d_1$ finishes first}\\{\sm\color{lpSlate}$d_0$ still in flight}};
\draw[->, lpBlueDark, line width=0.8pt] (s0.east) -- (s1.west);
\draw[->, lpRed, line width=0.8pt] (s1.east) -- (ooo.west);

\node[badbox, minimum width=3.95cm] (pwait) at (2.28, 0.68)
  {\sm\textbf{Unsafe partial wait: \texttt{wait 1}}\\{\sm\color{lpSlate}unblocks on $d_1$, read $A$ races}};
\node[okbox, minimum width=3.95cm] (dwait) at (6.82, 0.68)
  {\sm\textbf{Safe drain wait: \texttt{wait 2}}\\{\sm\color{lpSlate}waited $=$ issued, sync equiv.}};
\draw[->, lpRed, densely dashed, line width=0.75pt] (ooo.south west) -- (pwait.north east);
\draw[->, lpBlue, line width=0.85pt] (ooo.south) -- (dwait.north);

\draw[lpBlue!55, line width=0.7pt, rounded corners=2.5pt, fill=white] (9.40, 0.0) rectangle (19.25, 3.20);
\node[anchor=west, font=\rmfamily\bfseries\footnotesize, text=lpBlueDark] at (9.65, 2.90)
  {b \hspace{2pt} Abstract DMA states for double-buffered loops};

\node[fsm, fill=white, minimum width=1.30cm] (lemp) at (10.50, 1.40) {\sm\textbf{Idle}\\$q_\emptyset$};
\node[fsm] (l0) at (14.15, 2.02) {\sm\textbf{Slot 0}\\$q_0$};
\node[fsm] (l1) at (14.15, 0.78) {\sm\textbf{Slot 1}\\$q_1$};
\node[donebox] (endn) at (18.15, 1.40) {\sm\textbf{Drained}\\$q_\emptyset$};

\draw[->, lpBlueDark, line width=0.85pt] (lemp.east) to[out=22, in=180]
  node[above left, pos=0.46, font=\rmfamily\scriptsize, text=lpBlueDark, yshift=0.5pt] {$\tau_{\mathrm{pro}}$} (l0.172);
\draw[->, lpBlue, line width=0.9pt] (l0.335) to[out=-28, in=28, looseness=1.10]
  node[right, font=\rmfamily\scriptsize, text=lpBlueDark, xshift=1pt] {$\tau_{\mathrm{odd}}$} (l1.25);
\draw[->, lpBlue, line width=0.9pt] (l1.155) to[out=152, in=-152, looseness=1.10]
  node[left, font=\rmfamily\scriptsize, text=lpBlueDark, xshift=-1pt] {$\tau_{\mathrm{even}}$} (l0.205);
\draw[->, lpBlueDark, line width=0.85pt] (l0.east) to[out=-4, in=152]
  node[above, pos=0.48, font=\rmfamily\scriptsize, text=lpBlueDark, sloped, yshift=1pt] {$\tau_{\mathrm{tail}}^1$ (odd $n$)} (endn.160);
\draw[->, lpBlueDark, line width=0.85pt] (l1.east) to[out=4, in=-152]
  node[below, pos=0.48, font=\rmfamily\scriptsize, text=lpBlueDark, sloped, yshift=-1pt] {$\tau_{\mathrm{tail}}^0$ (even $n$)} (endn.200);
\end{tikzpicture}}
\caption{Asynchronous DMA verification in Workflow~1. Panel~a: two unit-sized copies $d_0$ and $d_1$ share a non-FIFO byte-counting semaphore. A partial wait can unblock on $d_1$ while $d_0$ is still writing~$A$, whereas a drain wait eliminates the race. Panel~b: abstract DMA state machine for double-buffered loops (Theorem~\ref{thm:loop_dma}). Checking the prologue~$\tau_{\mathrm{pro}}$, an even--odd cycle returning to~$q_0$, both parity exits, and base cases $\tau_1, \tau_2$ certifies every trip count $n \ge 1$ and remainder $r \ge 1$.}
\label{fig:dma}
\end{figure*}

Let $M$ be the kernel's parsed AST (Section~\ref{sec:safety_trust}), which records the iteration grid~$G$, block index maps, memory operands, VMEM allocations, and DMA events. Let $\mathcal{D}$ denote the caller-declared integer ranges for runtime SMEM scalars (Section~\ref{sec:background}). Each contract is encoded as a Lean~4 predicate over $M$ and $\mathcal{D}$ and verified by a sound checker.

\noindent\textbf{Index-map bounds and coverage (Contract~1).}
For each block index map~$f_a \colon G \times \mathcal{D} \to \mathbb{Z}^{r_a}$, the checker evaluates~$f_a$ by interval arithmetic over the bounded iteration grid~$G$, scalar ranges~$\mathcal{D}$, and declared bounds on SMEM table entries. Using the enclosing StableHLO operand shapes to determine~$N_a$, it checks index bounds ($0 \le f_a < N_a$), full output coverage, and SMEM lookup indices within each map.

\noindent\textbf{VMEM initialization and capacity (Contract~2).}
The checker rejects uninitialized reads from local VMEM allocations, unwritten outputs, partial writes that leave part of an output tile unwritten, and conditional output writes that can skip initialization under~$\mathcal{D}$. For tensors with padded tail tiles, it checks that padding elements are masked by selection and rejects zero-multiplication NaN leaks. It also verifies that total VMEM usage fits within the chip capacity.

\noindent\textbf{Output-block revisit freedom (Contract~3).}
Partitioning the grid into sequential slices~$p$ along fixed \texttt{parallel} axes and ordered steps $a_0 < a_1 < \dots$ along \texttt{arbitrary} axes, an output map $f_{\mathrm{out}}$ is revisit-free if for every $s \in \mathcal{D}$, $f_{\mathrm{out}}(p, a_2, s) = f_{\mathrm{out}}(p, a_1, s)$ whenever $f_{\mathrm{out}}(p, a_1, s) = f_{\mathrm{out}}(p, a_3, s)$ and $a_1 \le a_2 \le a_3$. For each compiler-managed output operand (such as \texttt{@transform\_2} in Fig.~\ref{fig:example}), Lean~4 proves revisit freedom via static dependency analysis, per-slice monotonicity, or bounded enumeration.

\noindent\textbf{Parallel write disjointness (Contract~4).}
For any two grid points $g_1, g_2 \in G$ differing along a \texttt{parallel} axis (including dual-core partitions) and in-bounds scalar entries in~$\mathcal{D}$, the checker verifies that their mapped output tiles are disjoint (or span non-overlapping element ranges when indexed in elements). When an input is aliased to an output, it additionally verifies that both share the same index map at every grid point in~$G$ and scalar entry in~$\mathcal{D}$.

{\clubpenalty=10000\noindent\textbf{Asynchronous DMA safety (Contract~5).}
Explicit DMA kernels produce traces of transfer starts, semaphore waits, and compute reads and writes. Because TPU semaphores count completed bytes under arbitrary completion order (Fig.~\ref{fig:dma}a), a trace must satisfy two invariants. First, \emph{semaphore conservation} requires every start to transfer positive bytes, cumulative waited bytes on each semaphore to remain bounded by issued bytes, and every semaphore to drain to zero at exit. Second, \emph{DMA race freedom} treats every transfer as in flight until its semaphore fully drains, keeping its buffers disjoint from intervening compute accesses and concurrent transfers. On straight-line traces, Lean~4 checks both invariants in one pass and proves deadlock freedom and equivalence to synchronous copies under any completion order (Theorem~\ref{thm:dma_equiv}).\par}

For double-buffered prefetch loops with a runtime trip count~$n$, Lean~4 tracks in-flight transfers and pending semaphore bytes in a finite abstract state (Fig.~\ref{fig:dma}b). If the last tile also has a runtime remainder~$r$, the checker represents pending bytes as $c + r \cdot u$ with non-negative integers $c, u$. Theorem~\ref{thm:loop_dma} then certifies every $n \ge 1$ and $r \ge 1$, and the checker verifies the $n = 0$ path separately whenever $\mathcal{D}$ allows zero trips.

\begin{theorem}
\label{thm:dma_equiv}
If a finite DMA trace~$\tau$ with non-overlapping transfer buffers satisfies semaphore conservation and DMA race freedom, then for every initial memory~$m_0$ and every reachable asynchronous state under non-FIFO DMA completion, execution remains deadlock-free until exit. At exit, all transfers have completed, every semaphore count is zero, and the final memory equals synchronous copy execution on~$m_0$.
\end{theorem}

\begin{proof}[Proof sketch]
We prove two invariants by induction over reachable asynchronous states. First, semaphore conservation maintains for every semaphore~$\sigma$ that $\mathrm{cnt}(\sigma) + p(\sigma) = I(\sigma) - W(\sigma)$ with $W(\sigma) \le I(\sigma)$, where $\mathrm{cnt}(\sigma)$ is the semaphore counter, $p(\sigma)$ is the total bytes of in-flight transfers on~$\sigma$, and $I(\sigma), W(\sigma)$ are cumulative issued and waited bytes in the executed prefix, with every in-flight transfer carrying positive bytes and every prior drain wait leaving no transfer on~$\sigma$ in flight. Before any wait for $b$ bytes on~$\sigma$, conservation gives $\mathrm{cnt}(\sigma) + p(\sigma) \ge b$, so either the wait fires immediately ($\mathrm{cnt}(\sigma) \ge b$) or an in-flight transfer on~$\sigma$ completes first ($p(\sigma) > 0$). Hence execution remains deadlock-free until exit. At exit, $I(\sigma) = W(\sigma)$ forces $\mathrm{cnt}(\sigma) = p(\sigma) = 0$, so every transfer has already completed. Second, flushing all currently in-flight copies onto the asynchronous memory always equals synchronous execution of the same trace prefix on~$m_0$. Because DMA race freedom keeps every in-flight copy conflict-free against concurrent copies and intervening compute accesses until its program-order drain wait, out-of-order completions and compute steps commute with flushing. Since all transfers have completed at exit, the final asynchronous memory equals synchronous execution on~$m_0$.
\end{proof}

\begin{theorem}
\label{thm:loop_dma}
Consider a double-buffered DMA loop whose traces for $n = 1, 2$ are $\tau_1, \tau_2$, and whose trace for $n \ge 3$ decomposes into a prologue~$\tau_{\mathrm{pro}}$, alternating steady-state iterations~$\tau_{\mathrm{odd}}$ and~$\tau_{\mathrm{even}}$, and parity-dependent tails~$\tau_{\mathrm{tail}}^1$ (odd~$n$) and~$\tau_{\mathrm{tail}}^0$ (even~$n$), with transfer sizes affine in a symbolic remainder $r \ge 1$ with non-negative coefficients. Suppose abstract execution over affine byte counts succeeds on $\tau_1$ and $\tau_2$ with drained exits, maps $\tau_{\mathrm{pro}}$ to an abstract state~$q_0$, transitions $q_0 \xrightarrow{\tau_{\mathrm{odd}}} q_1 \xrightarrow{\tau_{\mathrm{even}}} q_0$, and drains $\tau_{\mathrm{tail}}^1$ from~$q_0$ and $\tau_{\mathrm{tail}}^0$ from~$q_1$ to zero. Then for every $n \ge 1$ and $r \ge 1$, the instantiated trace satisfies semaphore conservation and DMA race freedom.
\end{theorem}

\begin{proof}[Proof sketch]
For any fixed remainder $r \ge 1$, interpreting each symbolic byte count $(c, u)$ as $c + r \cdot u$ maps every symbolic transition to a sound transition on the instantiated abstract DMA state preserving step admissibility and exact drain detection. After the prologue $\tau_{\mathrm{pro}}$ yields state $q_0$, the cycle $q_0 \xrightarrow{\tau_{\mathrm{odd}}} q_1 \xrightarrow{\tau_{\mathrm{even}}} q_0$ establishes by induction on $k = n - 3$ that the $k$-step steady-state prefix returns to $q_0$ when $k$ is even and to the intermediate state $q_1$ when $k$ is odd. Appending $\tau_{\mathrm{tail}}^1$ or $\tau_{\mathrm{tail}}^0$ respectively yields drained exit states, semaphore conservation, and DMA race freedom across the full instantiated trace for every $n \ge 3$ and $r \ge 1$, while the $\tau_1$ and $\tau_2$ checks discharge $n = 1, 2$.
\end{proof}

\noindent Workflow~1 also produces formal refutations for contract violations. Lean~4 either evaluates the failing checker on~$M$ or verifies a concrete counterexample (such as colliding grid points or a finite failing DMA trace) inside its kernel.

\subsection{MLIR Parsing and Proof Replay}
\label{sec:safety_trust}

Parsing large MLIR modules directly inside Lean~4's kernel is slow. To keep the parser outside the TCB while scaling linearly, a Python front end parses the raw MLIR into typed line records and a metadata table~$T$. Lean~4 serializes each record back to bytes and checks equality against the raw MLIR chunks, while delimiter checks verify operand token boundaries. It then verifies each entry of~$T$ and builds the AST~$M$ inside the kernel. For small modules or IR outside this record grammar, Workflow~1 parses the raw bytes directly in Lean~4.

A replay checker reloads every chunk, parse table, and safety proof in a new Lean~4 process under the three standard axioms, rejecting custom axioms, \texttt{sorry}, \texttt{partial}, \texttt{unsafe}, and native evaluation. Alongside execution safety, Workflow~2 verifies functional equivalence and mixed-precision safety against a JAX reference (Section~\ref{sec:translation}).

\section{Translating Mosaic MLIR and JAX to Lean~4}
\label{sec:translation}

To prove arithmetic and precision equivalence in Lean~4, Workflow~2 first runs two deterministic, LLM-free translators to encode the TPU kernel and its JAX reference into Lean~4 functions $K$ and $S$, as shown in Fig.~\ref{fig:arch}. One translator reads only the Mosaic MLIR module shared with Workflow~1, and the other reads only the reference \texttt{ClosedJaxpr}, which keeps $K$ independent of $S$. Both use one shared Lean~4 value-model tensor library and record the precision metadata checked in Section~\ref{sec:precision_gate}. Sections~\ref{sec:mosaic_to_lean} and~\ref{sec:jax_to_lean} describe the two translators.

\subsection{Translating Mosaic MLIR to Lean~4}
\label{sec:mosaic_to_lean}

The kernel translator turns Mosaic MLIR into a standalone Lean~4 function $K$ in two passes (Fig.~\ref{fig:example}b--c). The first pass encodes Mosaic ops into a typed intermediate form. It separates HBM from VMEM and SMEM and keeps grid and inner loops intact. The second pass writes $K$ using the shared Lean~4 value-model library. Each tensor is a function from a coordinate to its value, and each loop stays bounded, so tiles and loops are never unrolled. Translating real TPU kernels raises two challenges: modeling in-place writes in Lean~4 and handling runtime tile addresses.

\noindent\textbf{Functional memory with inverse-index writes.}
TPU kernels update tiles in place through stores and DMA copies, while Lean~4 has no mutable memory. Updating thousands of entries one by one would make the Lean code huge. Instead, the translator threads a memory map $m$ through the kernel, where $m(b, o)$ gives the value in buffer $b$ at offset $o$. When the kernel writes tile $v$ into buffer $b_{\mathrm{dst}}$, the translator records the written offsets $A$ and a round-trip inverse map $\mathrm{inv}(o)$ back into $v$ on the written tile:
\[
  m'(b, o) =
  \begin{cases}
    v(\mathrm{inv}(o)) & \text{if } b = b_{\mathrm{dst}} \text{ and } o \in A, \\
    m(b, o) & \text{otherwise.}
  \end{cases}
\]
A read at $o \in A$ in $b_{\mathrm{dst}}$ returns the new value from $v$. Any other read returns the old value $m(b, o)$. The translator models explicit DMA copies with this same synchronous update rule.

\noindent\textbf{Symbolic tiling and runtime addresses.}
Real TPU kernels such as ragged attention and MoE grouped matmul often compute tile addresses at runtime. These addresses come from two common patterns. For compiler-managed \texttt{BlockSpec} maps, the translator evaluates each index function symbolically over grid and SMEM variables. For dynamic slices and precomputed SMEM offset tables, it derives symbolic slice bounds and checks that table offsets grow from zero in non-negative bounded steps. In both cases, the translator expresses runtime tile addresses symbolically in Lean~4 without unrolling any loop.

\subsection{Translating JAX References to Lean~4}
\label{sec:jax_to_lean}

The reference translator converts a JAX reference in \texttt{ClosedJaxpr} form into a Lean~4 function $S$ in two passes. Because a \texttt{ClosedJaxpr} is already pure code with no mutable scratchpads or DMA, the first pass needs no memory map. Instead, it inlines pure tracing wrappers and encodes the equations in dependency order into a typed intermediate form. The second pass writes $S$ using the same shared Lean tensor and loop library as $K$. Aligning $S$ with real TPU kernels raises two further issues: modeling exact math without custom axioms and handling outer host wrappers.

\noindent\textbf{Exact number domains and abstract math functions.}
Both translators model tensor values over six exact types: rationals $\mathbb{Q}$, extended rationals with $\pm\infty$ and $\mathrm{NaN}$, integers, natural numbers, Booleans, and 32-bit bit-vectors. However, exact rationals cannot evaluate math functions such as \texttt{exp} and \texttt{rsqrt}. Both $K$ and $S$ therefore take them through a shared function parameter $f$ with zero custom axioms. When a proof needs algebraic laws, as in online softmax, both translators generalize $\mathbb{Q}$ to an abstract ordered field $R$ with $\exp(a + b) = \exp(a)\exp(b)$ and $\exp(t) > 0$, using Boolean masks instead of $-\infty$.

\noindent\textbf{Outer wrappers and caller bounds.}
Public kernel entry points rarely call a Pallas kernel directly. Instead, an outer Python wrapper often pads inputs, slices outputs, clamps metadata, or chains multiple launches. Mixing that host code into $K$ or $S$ would break the separation between Mosaic MLIR and the JAX reference. LePallas therefore translates this outer wrapper separately and places it in the equivalence theorem connecting $K$ and $S$. From the same outer wrapper, LePallas also extracts scalar bounds that hold on every path reaching a kernel launch. These bounds become explicit hypotheses on the equivalence theorem, so the proof assumes only ranges guaranteed by the caller.

\section{Functional Equivalence and Precision Safety}
\label{sec:equiv_numerics}

\subsection{Proving Functional Equivalence in Lean~4}
\label{sec:proving_equiv}
Workflow~2 first applies the translators from Sections~\ref{sec:mosaic_to_lean}
and~\ref{sec:jax_to_lean} to produce Lean~4 definitions $K$ and $S$; if either
translator encounters a pattern it cannot model, such as dynamic buffer
aliasing, Workflow~2 stops and reports the kernel as unsupported instead of
emitting a partial proof.\footnote{Workflow~1 runs independently on the same
module and may still certify or refute its execution safety
(Section~\ref{sec:safety}).}
Otherwise, $K$ and $S$ meet in a single Lean~4 equivalence theorem:
\[
  \forall f,\; \forall x,\quad K(f, x) = S(f, x).
\]
Because both $K$ and $S$ are coordinate-lookup functions built from a shared
library of Lean combinators, the proof establishes equality at a single
symbolic output coordinate $i$ rather than checking every element of a tile
(e.g., $128 \times 128$ elements).
An external proof generator builds this proof by selecting proof steps and
pre-proved loop rules.
If a kernel uses asynchronous DMA, the translator models those transfers as synchronous copies in~$K$.
Theorem~\ref{thm:dma_equiv} proves this model sound whenever Workflow~1 certifies the kernel.
For the 27 proved kernels with async DMA that Workflow~1 does not certify, synchronous DMA behavior remains an explicit assumption.
The proof then traces~$i$ back through view lookups in~$S$ on the JAX side, and on the
kernel side, it simplifies memory updates in~$K$ using the inverse-index rule
from Section~\ref{sec:mosaic_to_lean} and matches compact loops---such as tiled
sums, matrix multiplications, or online softmax via algebraic exponential
laws---to~$S$.
Finally, the replay checker replays the resulting proof from
scratch in a new Lean~4 process under Lean~4's three standard axioms.

\noindent\textbf{Inverse-index simplification.} 
At a general output coordinate~$i$, Lean~4 simplifies memory reads with the touched-offset predicate and round-trip inverse proof in each tile write rule from Section~\ref{sec:mosaic_to_lean}: a lookup either resolves directly to the stored value or skips non-overlapping updates without expanding whole tiles. Because shape views across 1D through 5D tensors only compose index formulas, both $K$ and $S$ stay compact, and Lean~4 matches their coordinate expressions without building intermediate tiles.

\noindent\textbf{Structure-directed proof planning and loop libraries.} On deeply tiled production kernels, blind simplification stalls on repeated buffer updates. A  proof planner instead inspects the loop nests and views of $K$ and $S$ and selects targeted tactics from reusable Lean~4 libraries. Algebraic fold lemmas prove tiled reductions, MoE grouped matmuls, split inner-dimension contractions, and per-block quantized GEMMs equal to their reference sums. Other libraries provide bit-vector and Hadamard identities for quantized transforms, as well as rewrite rules for strided 2D slices, transposes, and chunk recurrences in linear attention. 
For tiled FlashAttention, Lean~4 proves that online softmax with running-maximum rescaling equals exact attention from two exponential laws in~$f$: $\exp(a+b)=\exp(a)\exp(b)$ and $\exp(t)>0$. 
After the proof is constructed, Lean~4 checks every proof step under standard axioms.

\subsection{Mixed-Precision Checks}
\label{sec:precision_gate}
Treating floating-point casts (\texttt{arith.extf}, \texttt{arith.truncf}) as identity over $\mathbb{Q}$ creates one clear blind spot. Under this model, an \texttt{fp32} accumulator and one that rounds intermediate sums to \texttt{bfloat16} and back have the same rational semantics.

\noindent\textbf{Why exact rationals miss precision loss.} The unit roundoff of \texttt{bfloat16} is $u_{\mathrm{bf16}} = 2^{-8}$, which is $65{,}536\times$ coarser than $u_{\mathrm{fp32}} = 2^{-24}$. At $x_0 = 1024$, the \texttt{bf16} unit in the last place is $\ulp_{\mathrm{bf16}}(1024) = 8$. As a result, round-to-nearest-even with flush-to-zero gives $\rneFtz(\mathrm{bf16}, 1024 + 1) = 1024$, whereas $\rneFtz(\mathrm{fp32}, 1024 + 1) = 1025$. Over $\mathbb{Q}$, $e_{\mathrm{ok}} = x_0 +_{\mathrm{fp32}} x_1$ and $e_{\mathrm{trunc}} = \mathrm{cast}_{\mathrm{fp32}}(\mathrm{cast}_{\mathrm{bf16}}(x_0 +_{\mathrm{fp32}} x_1))$ are equal. At $(1024,1)$, their floating-point evaluations give $1025$ and $1024$, respectively.

\noindent\textbf{Why static checks complement error bounds.} Recursive error bounds can be tight for small polynomial kernels. For nonlinear operations such as \texttt{exp}, \texttt{divf}, and \texttt{rsqrt}, worst-case Lipschitz constants can make the bounds too loose to reveal smaller errors introduced by intermediate \texttt{bf16} rounding. 
We therefore pair exact-$\mathbb{Q}$ equivalence with a static check for precision loss relative to the reference. 
Lean~4 verifies the extracted summary inside each proof goal.

\noindent\textbf{Four-step precision check.} Our checker walks lowered Mosaic MLIR across nested \texttt{scf.for}, \texttt{scf.while}, \texttt{scf.if}, \texttt{tpu.trace}, and \texttt{tpu.region} blocks and compares it against the reference \texttt{ClosedJaxpr}:
\begin{enumerate}
    \item \textbf{Minimum matmul precision.} Checks operand and output formats as well as \texttt{\#tpu.contract\_precision}. An omitted attribute defaults to \texttt{bf16} input contraction (\texttt{DEFAULT}), \texttt{bf16x3} matches \texttt{HIGH}, and \texttt{fp32} matches \texttt{HIGHEST}. Both accumulator width and contraction precision must meet or exceed those of the reference \texttt{dot\_general}.
    \item \textbf{Tracking narrowed values.} Separates lossless input promotion (\texttt{arith.extf} on read-only inputs) from lossy narrowing inside the kernel (\texttt{arith.truncf}, \texttt{tpu.reduce\_precision}, or reloading from a narrow writable buffer). The analysis marks values that may have lost precision through narrowing as \emph{tainted} and propagates this mark through subsequent operations. Widening with \texttt{arith.extf} does not remove the mark. The analysis assigns a 16-bit effective format width to a \texttt{tpu.matmul} result combined with a tainted buffer, even when its runtime type is \texttt{fp32}.
    \item \textbf{Loop fixed points and other reductions.} Propagates narrowing taint until a pass changes nothing, failing closed if convergence exceeds four passes, across \texttt{scf.for}/\texttt{scf.while} loop-carried values, sequential grid axes, VMEM read-modify-write loops, and \texttt{vector.multi\_reduction} ops.
    \item \textbf{Cast roles and boundary dtypes.} Classifies every floating-point cast across sibling regions into eight roles and checks that kernel input and output dtypes match the JAX reference (as in \texttt{matmul\_kernel} in Fig.~\ref{fig:example}, whose exit \texttt{arith.truncf} narrows the \texttt{fp32} accumulator to match the \texttt{bf16} reference output).
\end{enumerate}

\noindent\textbf{Lean~4 reflection, benign patterns, and scope.} A deterministic extractor embeds the four-step summary in each kernel's proof module. Lean~4 checks the precision contract by reflection alongside functional equivalence, so the proof planner outside the TCB cannot skip the gate. Treating the multi-pass \texttt{fp32} contraction rule as advisory separates narrowing and accumulator bugs from single-pass MXU policy. To reduce false alarms on safe code, we exempt monotonic maximum scans, disjoint masked merges, write-only staging buffers, reference-matched narrow multipliers, and a single \texttt{bfloat16}~\cite{kalamkar2019bfloat16} round-trip at kernel exit outside any loop accumulator when the reference performs the same narrowing. In MaxText, this exit-only exemption clears the post-apply backward pass but still rejects per-tile \texttt{bf16} gradient truncation in the coefficient backward kernel. The gate rules out unmatched narrowing, accumulator taint, and width or pass-count downgrades. However, \texttt{fp32} reassociation, overflow, flush-to-zero underflow, and tight ULP bounds for nonlinear operations remain outside its scope.

\subsection{Executable Counterexamples}
\label{sec:refutation}

When a kernel fails the verification, the failed property can be leveraged to find executable counterexamples on the kernel.
To confirm each defect, a runtime driver runs the unmodified kernel in JAX TPU interpret mode with simulated DMAs and semaphores. Its boundary and random inputs target tile edges, masks, quantization scales, and log-decay clamps. The driver reproduces out-of-bounds faults on valid finite inputs where the JAX reference succeeds. It compares runs with zero-filled and NaN-filled scratchpads to isolate genuine stale-VMEM leaks from interpreter artifacts.

\section{Evaluation}
\label{sec:eval}

We evaluate LePallas across 242 supported unmodified kernels (202 in Workflow~1, 240 in Workflow~2) from 6 repositories, covering nearly all major open-source TPU Pallas libraries. Every check runs offline on commodity CPUs so teams can verify TPU kernels without reserving accelerator hardware. Our evaluation addresses the following research questions:
\begin{enumerate}
    \item[\textbf{RQ1}] What end-to-end coverage do both workflows achieve across production kernels?
    \item[\textbf{RQ2}] What does each verification layer add, and how faithful are the isolated front-end translators?
    \item[\textbf{RQ3}] Which real defects does each layer expose that the others miss?
    \item[\textbf{RQ4}] What is the offline verification cost, and where do the scope limits lie?
\end{enumerate}

\noindent\textbf{Experimental setup.}
Each benchmark unit corresponds to an unmodified kernel entry point collected from pinned November~2026 snapshots of the 6 repositories in Table~\ref{tab:eval_summary}, with per-repository versions and snapshot dates detailed in Table~\ref{tab:repo_snapshots}. Both workflows run independently on the supported kernels across these six repositories. Every certified theorem must pass replay in a new Lean~4 process with zero unproven steps and standard axioms only. 
All runs use 64-vCPU x86-64 hosts with 117\,GiB RAM and Lean~4.33.1 with its core library only, under a 44\,GiB memory cap and a 1,500\,s per-target timeout.

\begin{table*}[!t]
\centering
\caption{End-to-End Verification Results Across 242 In-Scope Open-Source TPU Pallas Kernels from 6 Production Repositories}
\label{tab:eval_summary}
\setlength{\tabcolsep}{5.4pt}
\renewcommand{\arraystretch}{0.95}
\footnotesize
\sbox{\tblbox}{%
\begin{tabular}{@{}l @{\hspace{10pt}} r r r r @{\hspace{10pt}} r r r r @{\hspace{10pt}} r@{}}
\toprule
& \multicolumn{4}{c}{\textbf{Execution Safety}} & \multicolumn{4}{c}{\textbf{Equivalence \& Precision}} & \\
\cmidrule(lr){2-5}\cmidrule(lr){6-9}
\textbf{Repository} & \textbf{Total Supported} & \textbf{Proved} & \textbf{Confirmed Viol.} & \textbf{Inconc.} & \textbf{Total Supported} & \textbf{Proved} & \textbf{Confirmed Viol.} & \textbf{Inconc.} & \textbf{Dual Cert.} \\
\midrule
JAX Pallas~\cite{jax2018} & 14 & 12 & 2 & 0 & 15 & 12 & 3 & 0 & 12 \\
JAXBench~\cite{tschand2026jaxbench} & 16 & 14 & 2 & 0 & 18 & 14 & 4 & 0 & 14 \\
MaxText~\cite{maxtext} & 48 & 32 & 4 & 12 & 59 & 43 & 2 & 14 & 31 \\
Qwix~\cite{qwix2024} & 12 & 11 & 1 & 0 & 12 & 10 & 2 & 0 & 10 \\
Tokamax~\cite{tokamax} & 66 & 51 & 6 & 9 & 82 & 54 & 14 & 14 & 39 \\
TPU Inference~\cite{tpuinference} & 46 & 18 & 11 & 17 & 54 & 22 & 14 & 18 & 17 \\
\midrule
\textbf{Total} & \textbf{202} & \textbf{138} & \textbf{26} & \textbf{38} & \textbf{240} & \textbf{155} & \textbf{39} & \textbf{46} & \textbf{123} \\
\bottomrule
\end{tabular}}%
\usebox{\tblbox}\par\vspace{1.5pt}%
\parbox{\wd\tblbox}{\raggedright\footnotesize
Execution Safety reports kernels certified safe or rejected in Lean~4 under Section~\ref{sec:safety}, using caller-declared scalar bounds when prefetched SMEM metadata is present; Equivalence \& Precision reports Lean~4 equivalence and precision proofs or reproducible counterexamples. Each workflow's \textbf{Total} counts kernels passing its scope pre-checker (200 in both, 242 in at least one); \textbf{Inconc.} counts kernels without a proof or executable counterexample. \textbf{Dual Cert.} counts kernels certified by both workflows.}
\end{table*}

\subsection{End-to-End Verification Coverage}
\label{sec:eval_coverage}

Table~\ref{tab:eval_summary} summarizes end-to-end verification across the 242 supported kernels, from attention and matrix multiplication to quantization and MoE. LePallas certifies 123 kernels under both workflows together. Across both workflows, 51 distinct kernels exhibit confirmed violations: 39 in Workflow~2 (27 core bugs and 12 edge-case or contract violations), 26 in Workflow~1, with 14 flagged by both, as detailed in Section~\ref{sec:eval_defects} and Table~\ref{tab:oss_partition}.

\paragraph{Inconclusive cases.} 
Among supported kernels, Workflow~1 leaves 38 inconclusive (18.8\%): 22 with an in-flight DMA spanning a data-dependent branch, 7 with an in-flight DMA spanning loop iterations, 1 symbolic DMA range whose disjointness is not statically proved, and 8 large-module Lean~4 replays stopped at the 44~GiB memory cap.
Workflow~2 leaves 46 inconclusive (19.2\%): 20 requiring runtime SMEM invariants or symbolic values not fixed by the inputs, 11 hitting analysis or proof-search budgets, 7 exceeding static schedule-analysis limits, 4 with undischarged proof side conditions, 3 with unresolved symbolic semaphore waits or integer range bounds, and 1 MaxText precision-gate rejection (Table~\ref{tab:prec_controls}).

\subsection{Layer Ablations and Translator Validation}
\label{sec:eval_ablation}

  \paragraph{Complementarity of the two workflows.}
  Execution safety and functional equivalence catch distinct failure classes; neither implies the other. Thirteen kernels certified safe by Workflow~1 still fail Workflow~2 with confirmed arithmetic bugs---including Qwix left-hand quantized matmul (wrong global quantization scale), Tokamax GDN-2/Raven/RWKV-7 (anchor-clamping error), and TPU Inference blockwise quantized matmul (dropped trailing block)---showing that memory- and race-safety alone certifies kernels that compute wrong answers. Conversely, 12 kernels flagged for safety-contract violations by Workflow~1 are not caught by Workflow~2 (including 4 that Workflow~2 proves under its sequential value model), showing that equivalence checking alone misses low-level memory and contract hazards.

\noindent\textbf{Precision-gate ablation.}
Exact rational equivalence proofs ignore floating-point casts, so disabling the precision gate hides narrowing errors. Among the 155 proved kernels, the precision gate identifies 24 kernels that downcast \texttt{fp32} matmul inputs to \texttt{bf16} on the MXU as advisory policy warnings instead of blocking precision bugs, detailed in Table~\ref{tab:prec_controls}. Across the full corpus, it also flags the mixed-precision softmax rounding defects in TPU Inference ragged paged attention v3 and context-parallel RPA v3.

\noindent\textbf{Translator validation.}
Because both IR translators lie outside the Lean~4 kernel, we check both miscompilation of valid kernels and missed faults on defective kernels. On valid inputs, every kernel encoded by our Mosaic translator passes differential testing against JAX TPU interpret mode with zero discrepancies. On defective inputs, LePallas rejects all 12 seeded scale and bias faults across the 6 repositories and reproduces the upstream defects in Table~\ref{tab:defect_families} through the full pipeline.

\begin{table*}[!t]
\centering
\caption{Representative Public-GitHub Upstream Defects by Verification Layer}
\label{tab:defect_families}
\setlength{\tabcolsep}{4.0pt}
\renewcommand{\arraystretch}{0.98}
\footnotesize
\sbox{\tblbox}{%
\begin{tabular}{@{}>{\raggedright\arraybackslash}p{1.40cm} >{\raggedright\arraybackslash}p{4.00cm} >{\raggedright\arraybackslash}p{6.95cm} >{\raggedright\arraybackslash}p{4.15cm}@{}}
\toprule
\textbf{Layer} & \textbf{Kernel and Repository} & \textbf{Root Cause and Trigger} & \textbf{Impact} \\
\midrule
Safety & Gated DeltaNet, TPU Inference & Overwrites a double-buffered on-chip state slot before the prior async store DMA completes on batches of $\ge 3$ blocks or sequences & Write-after-read race where later requests overwrite earlier saved states in HBM \\\addlinespace[1.5pt]
Safety$^\dagger$ & PagedAttention \& RPA, JAX Pallas & Non-inlined sequence grid skips zero-init on zero-length padding slots, and RPA skips the wait loop after an unconditional prefetch on empty batches & Copies stale output from the prior request across batches, or leaks an unawaited DMA semaphore \\\addlinespace[1.5pt]
Equiv. & GDN-2, Raven, RWKV-7, Tokamax & Splits $\exp(g_i - g_j)$ around a chunk anchor~$g_0$ and clamps each exponent (above by~$80$ in GDN-2/Raven, to $[-80, 80]$ in RWKV-7), breaking cancellation when a 64-token decay span exceeds~$80$ & Diagonal self-weights collapse toward~$0$ in GDN-2/Raven, and decayed off-diagonal weights inflate to~$1$ in RWKV-7 \\\addlinespace[1.5pt]
Equiv. & Blockwise quantized matmul, TPU Inference & Wrapper pads unaligned inputs to full tiles, but the kernel computes its final reduction step from the unpadded length & Drops padded trailing feature blocks, or omits all output writes on short inputs \\\addlinespace[1.5pt]
Equiv. & DeepSeek-V3 MLA backward, MaxText & Splits each token block into fixed row chunks by floor division without checking divisibility & Skips remainder gradient rows and leaves uninitialized outputs on unaligned block sizes \\\addlinespace[1.5pt]
Precision & Ragged paged attention v3, TPU Inference & Casts the row maximum~$m$ of \texttt{fp32} logits~$s$ to \texttt{bf16} before computing $\exp(s - m)$, and the context-parallel loop repeats this despite \texttt{fp32} buffers & Downward rounding makes $s - m > 0$, which can overflow finite logits to NaN and negates \texttt{fp32} underflow guards \\
\bottomrule
\end{tabular}}%
\usebox{\tblbox}\par\vspace{1.5pt}%
\parbox{\wd\tblbox}{\raggedright\footnotesize
All 7 families (row~2 combines two JAX Pallas defects) were present in the evaluated November~2026 public GitHub snapshots and are reachable through public kernel entry points. The JAX Pallas defects also appear in copied JAXBench workloads. $^\dagger$Counted under Workflow~2 in Table~\ref{tab:eval_summary}.}
\end{table*}

\subsection{Real-World Upstream Defects}
\label{sec:eval_defects}

Across the 51 distinct kernels flagged across both workflows, Workflow~2 confirms 39 violations via executable counterexamples (27 core bugs and 12 edge-case or contract violations) and Workflow~1 flags 26 safety violations (12 unique to Workflow~1). Table~\ref{tab:defect_families} summarizes 7 representative bug families from the evaluated November 2026 public GitHub snapshots, each reachable through a public kernel entry point, and Tables~\ref{tab:repo_snapshots}--\ref{tab:prec_controls} detail repository versions, violation breakdowns, additional families, and precision-gate checks.
We examine these families below by the verification layer that detects them: execution safety, functional equivalence, and precision safety.

\noindent\textbf{Execution safety.}
Workflow~1 checks asynchronous DMA synchronization and scratchpad initialization across all control paths, independent of hardware timing or output masking. In TPU Inference, the Gated DeltaNet linear-attention kernels for Qwen3.5 and Qwen3-Next exhibit write-after-read races on double-buffered VMEM slots once a batch reaches three decode blocks or sequences: a prefetch load or vector store overwrites a slot before the prior store semaphore drains, which contradicts an inline comment in the v2 scan kernel. Hardware tests pass under light memory traffic, but a legal delayed DMA completion order overwrites earlier recurrent states in HBM with data from later requests. In JAX Pallas, which backs paged KV-cache serving for Llama~3, Llama~4, and Qwen3, Workflow~2 catches two batch-padding defects (Table~\ref{tab:eval_summary}). On paged attention's non-inlined sequence-grid path, zero-length padding slots skip initialization and copy stale VMEM from the preceding request into the next batch entry. In ragged paged attention, an empty batch on an idle data-parallel replica skips the wait loop after an unconditional prefetch and leaks an unawaited DMA semaphore.

\noindent\textbf{Functional equivalence.}
Workflow~2 compares lowered kernels symbolically against JAX references to catch arithmetic defects in memory-safe code. In Tokamax, the linear-attention kernels for Gated DeltaNet-2, Raven, and RWKV-7 rewrite pairwise decay $\exp(g_i - g_j)$ as $\exp(g_i - g_0)\exp(g_0 - g_j)$ around a chunk anchor~$g_0$ and clamp each exponent above by~$80$ or to~$[-80, 80]$. Once cumulative log-decays in a 64-token chunk differ from $g_0$ by more than $80$, clamping breaks the $g_0$ cancellation. Diagonal weights $\exp(0) = 1$ then collapse toward zero in Gated DeltaNet-2 and Raven, and heavily decayed off-diagonal weights inflate to $1$ in RWKV-7. Upstream tests missed all 8 forward and backward kernels because they sample per-token decays between $-1$ and $0$. Unchecked floor division causes a second class of defects. In TPU Inference blockwise quantized matmul, the kernel derives its final reduction step from the unpadded input length and drops padded trailing blocks. In MaxText, the DeepSeek-V3 multi-head latent attention backward kernel splits token blocks by floor division and skips unaligned remainder gradient rows.

\noindent\textbf{Precision safety.}
Exact rational equivalence ignores floating-point casts, so our Lean-reflected precision gate checks mixed-precision narrowing separately. In TPU Inference, ragged paged attention v3 powers long-context serving for models such as DeepSeek-V3, Llama~4, and Qwen3. The kernel keeps attention logits~$s$ in \texttt{fp32}, but casts the row maximum~$m$ to \texttt{bf16} before computing $\exp(s - m)$. Whenever~$m$ rounds down, $s - m$ becomes positive, which breaks the safe-softmax bound $\exp(s - m) \le 1$ and can overflow finite logits to NaN. Although its context-parallel variant allocates \texttt{fp32} buffers for the running softmax maximum and sum to avoid underflow, the inner loop still truncates both values to \texttt{bf16}, which triggers the same overflow and negates the \texttt{fp32} safeguard.

\subsection{Verification Overhead and Limitations}
\label{sec:eval_cost}

\noindent\textbf{Offline verification cost.}
Across the 242 public kernels, LePallas completes offline verification on standard CPU hosts in minutes per target. End-to-end equivalence checking finishes in a median of $84.4\,$s per proved kernel, with p90, p99, and max times of $228.3\,$s, $621.7\,$s, and $923.4\,$s, and $13.0\,$s per failing kernel. Most of this cost lies in proof generation and replay: deterministic IR extraction takes $0.15\,$s and IR pre-checks take $0.12\,$s, symbolic encoding and Lean~4 proof generation take $27.9\,$s, and replay in a new Lean~4 process takes $51.1\,$s over proof bundles with a median length of 1,039 lines. For execution safety, replay in a new Lean~4 process takes a median of $31.2\,$s with $2.17\,$GiB peak memory.

\noindent\textbf{Scope and limitations.}
Verification stops at single-chip Mosaic MLIR before backend code generation. Downstream backend compiler passes remain part of the trusted computing base for compiled execution, while multi-chip collectives and SparseCore concurrency lie outside our current verification scope. Each certificate applies to the tensor shapes, block sizes, and caller-supplied scalar bounds recorded in the checked IR, and assumes that HBM slice and SMEM lookup indices inside the kernel body remain in bounds. The precision gate rejects unmatched precision reductions, lower-width casts, and narrow loop accumulators. Floating-point reassociation and tight nonlinear ULP error bounds remain future work.

\section{Related Work}
\label{sec:related}

\noindent\textbf{GPU and accelerator kernel verification.} Prior kernel verifiers focus primarily on GPUs. GPUVerify~\cite{gpuverify2012}, VerCors~\cite{blom2017vercors}, and Faial~\cite{cogumbreiro2021faial} prove race and barrier safety for CUDA and OpenCL kernels, and TensorRace~\cite{yang2026tensorrace} extends data-race checking to asynchronous operations on Hopper and Blackwell GPUs. Volta~\cite{driscoll2026volta} checks GPU kernels for equivalence, SentryWard~\cite{wu2026sentryward} adds warp-specialized kernels with asynchronous barriers, and ProofWright~\cite{chatterjee2025proofwright} checks LLM-generated CUDA kernels with VerCors and Rocq. A recent group of systems uses Lean~4. LARK~\cite{lark2026} proves equivalence to a PyTorch reference and refuses asynchronous operations and \texttt{bf16} types. Browne et al.~\cite{browne2026proving} prove basic neural-network operators with Lean and VerCors. Koska et al.~\cite{koska2026ptx} formalize PTX in Lean with asynchronous copies and \texttt{mbarrier} synchronization. TensorLean~\cite{qiang2026tensorlean} mechanizes PTX semantics in Lean~4 and checks production kernels with SMT solvers. By contrast, LePallas targets TPU Pallas~\cite{pallas2024} in Lean~4, modeling tile index maps, output revisits, byte-counting DMA semaphores, and mixed-precision MXU contracts~\cite{jouppi2017tpuv1,jouppi2020cacm,jouppi2023tpuv4}.

\noindent\textbf{Testing of TPU kernels and compilers.} Existing TPU checkers rely on testing. Cano et al.~\cite{cano2026xla} fuzz the XLA TPU compiler and bisect failing graphs differentially. JAXBench~\cite{tschand2026jaxbench}, like KernelBench~\cite{ouyang2025kernelbench} on GPUs, accepts a generated kernel when its outputs match a reference within a tolerance on random inputs. LePallas proves execution safety and equivalence for all inputs within the checked shapes and declared ranges and for all DMA completion orders.

\noindent\textbf{Compiler and tensor-program verification.} CompCert~\cite{leroy2009compcert} pioneers verified C compilation, while Alive2~\cite{lopes2021alive2} and \texttt{mlir-tv}~\cite{bang2022mlirtv} bring translation validation to LLVM and MLIR. Bhat et al.~\cite{bhat2024peephole} verify peephole rewrites over MLIR-style SSA in Lean~4. These systems check the compiler. LePallas checks the kernel before backend code generation, so the two are complementary. One level up, TASO~\cite{jia2019taso} and TensorRight~\cite{arora2025tensorright} verify rewrites between tensor-operator graphs and take each operator's implementation as given. LePallas verifies that implementation for Pallas kernels. Exo~\cite{ikarashi2022exo} and ATL~\cite{liu2022atl} derive an optimized kernel from a simple program through semantics-preserving rewrites, so it is correct by construction. LePallas instead proves the finished kernel equal to a JAX reference, so it applies to hand-written and LLM-generated kernels alike.

\noindent\textbf{Floating-point verification.} Flocq~\cite{flocq2011}, Gappa~\cite{dedinechin2011gappa}, and FPTaylor~\cite{solovyev2018fptaylor} formalize IEEE~754 rounding bounds, and Fasi et al.~\cite{fasi2021numerical} characterize GPU Tensor Core arithmetic by experiment. Among kernel verifiers, LARK and Koska et al. prove results in exact arithmetic~\cite{lark2026,koska2026ptx}, Browne et al. reason over \texttt{fp32} values~\cite{browne2026proving}, and TensorLean infers round-off bounds~\cite{qiang2026tensorlean}. LePallas pairs exact-arithmetic equivalence with a static precision gate that rules out unmatched narrowing casts and narrow accumulators relative to the reference.

\section{Conclusion}
We presented LePallas, a Lean~4 verification framework for TPU Pallas kernels at the pre-codegen Mosaic MLIR boundary. Its two workflows verify single-chip execution safety directly from the parsed IR and prove functional and mixed-precision equivalence against a JAX reference through strictly isolated translators, replaying every proof under standard axioms. 
In our evaluation over 6 open-source repositories (242 supported kernels: 202 for execution safety and 240 for equivalence and precision), LePallas certifies 138 kernels for execution safety, 155 for equivalence and precision, and 123 under both workflows, identifying 51 distinct kernels with confirmed violations (39 in Workflow~2, 26 in Workflow~1, and 14 flagged by both).
Extending LePallas to multi-chip collectives, SparseCore concurrency, and quantitative floating-point error bounds remains future work.

\input{references}
\clearpage
\onecolumn
\input{appendix}

%% file: appendix.tex
\providecommand{\evaltablestyle}{%
  \centering
  \footnotesize
  \renewcommand{\arraystretch}{0.84}%
  \setlength{\abovecaptionskip}{2pt}%
  \setlength{\belowcaptionskip}{2pt}}
\providecommand{\evaltablebreak}{\vspace{6pt}}
\appendix
\renewcommand{\thesection}{Appendix~\Alph{section}}
\section{Additional Evaluation Tables}
\label{app:tables}

\begin{table}[!htbp]
\evaltablestyle

\caption{Public GitHub Repositories and Versions Evaluated (Nov 2026)}
\label{tab:repo_snapshots}
\setlength{\tabcolsep}{6.5pt}
\sbox{\tblbox}{%
\begin{tabular}{@{}l l l l r r@{}}
\toprule
\textbf{Repository} & \textbf{Public Source} & \textbf{Version / Ref} & \textbf{Snapshot Date} & \textbf{Workflow~1} & \textbf{Workflow~2} \\
\midrule
JAX Pallas~\cite{jax2018} & \texttt{github.com/jax-ml/jax} & \texttt{v0.12.1} & 2026-11-12 & 14 & 15 \\
JAXBench~\cite{tschand2026jaxbench} & \texttt{github.com/AI-Hypercomputer/accelerator-agents} & \texttt{JAXBench/benchmark}, \texttt{55a97e9d} & 2026-11-12 & 16 & 18 \\
MaxText~\cite{maxtext} & \texttt{github.com/AI-Hypercomputer/maxtext} & \texttt{v0.2.6}, \texttt{bd8ad557} & 2026-11-28 & 48 & 59 \\
Qwix~\cite{qwix2024} & \texttt{github.com/google/qwix} & \texttt{v0.1.10} & 2026-11-18 & 12 & 12 \\
Tokamax~\cite{tokamax} & \texttt{github.com/openxla/tokamax} & \texttt{v0.0.17}, \texttt{a6d7fa3a} & 2026-11-16 & 66 & 82 \\
TPU Inference~\cite{tpuinference} & \texttt{github.com/vllm-project/tpu-inference} & \texttt{v0.32.0}, \texttt{c3408b76} & 2026-11-18 & 46 & 54 \\
\midrule
\textbf{Total, 6 OSS repos} & --- & --- & \textbf{Nov 12--28, 2026} & \textbf{202} & \textbf{240} \\
\bottomrule
\end{tabular}}%
\usebox{\tblbox}\par\vspace{1pt}%
\parbox{\wd\tblbox}{\raggedright\footnotesize
Across these six snapshots, 242 distinct kernels are supported by at least one workflow (202 by Workflow~1, 240 by Workflow~2, and 200 by both). All bug counts in Section~\ref{sec:eval} reflect the code at these commits.}

\evaltablebreak

\caption{Workflow~2 Breakdown (240 Supported Kernels) and Audit of 39 Confirmed Violations}
\label{tab:oss_partition}
\setlength{\tabcolsep}{7.5pt}
\sbox{\tblbox}{%
\begin{tabular}{@{}l r r r r @{\hspace{14pt}} r r@{}}
\toprule
& \multicolumn{4}{c}{\textbf{Workflow~2 Results (240 Kernels)}} & \multicolumn{2}{c}{\textbf{Audit of 39 Violations}} \\
\cmidrule(lr){2-5}\cmidrule(l){6-7}
\textbf{OSS Repository} & \textbf{Total Supported} & \textbf{Proved} & \textbf{Confirmed Viol.} & \textbf{Inconc.} & \textbf{Core Bugs} & \textbf{Edge / Contract} \\
\midrule
JAX Pallas~\cite{jax2018} & 15 & 12 & 3 & 0 & 1 & 2 \\
JAXBench~\cite{tschand2026jaxbench} & 18 & 14 & 4 & 0 & 1 & 3 \\
MaxText~\cite{maxtext} & 59 & 43 & 2 & 14 & 1 & 1 \\
Qwix~\cite{qwix2024} & 12 & 10 & 2 & 0 & 2 & 0 \\
Tokamax~\cite{tokamax} & 82 & 54 & 14 & 14 & 9 & 5 \\
TPU Inference~\cite{tpuinference} & 54 & 22 & 14 & 18 & 13 & 1 \\
\midrule
\textbf{Total, 6 OSS repos} & \textbf{240} & \textbf{155} & \textbf{39} & \textbf{46} & \textbf{27} & \textbf{12} \\
\bottomrule
\end{tabular}}%
\usebox{\tblbox}\par\vspace{1pt}%
\parbox{\wd\tblbox}{\raggedright\footnotesize
Left: Workflow~2 counts matching Table~\ref{tab:eval_summary}. Right: manual audit of the 39 Workflow~2 violations into 27 core bugs and 12 edge-case or contract violations (9 edge-case/contract bugs plus 3 uninitialized-output or precondition contract mismatches). Twelve additional kernels violate only Workflow~1, giving 51 distinct violations across both workflows in Section~\ref{sec:eval_coverage}.}

\evaltablebreak

\caption{Additional Confirmed Bugs Beyond Table~\ref{tab:defect_families}}
\label{tab:remaining_bugs}
\setlength{\tabcolsep}{3.5pt}
\sbox{\tblbox}{%
\begin{tabular}{@{}l l >{\raggedright\arraybackslash}p{7.8cm} l@{}}
\toprule
\textbf{Kernel Family} & \textbf{Category} & \textbf{Root Cause} & \textbf{Evidence} \\
\midrule
GDN triangular solve, TPU Inf. & Core / Floor-div & Row-chunk floor division drops remainder rows $16\text{--}23$ & Exec.\ counterex. \\
Non-neg.\ top-k packer, Tokamax & Core / Padding leak & Leaks negative entries (e.g., $-50$) instead of $-1$ padding & Exec.\ counterex. \\
PagedAttn inline-seq, JAXBench & Edge / Mask bypass & Additive mask bypassed on out-of-length KV padding & Exec.\ counterex. \\
Native sparse attn., Tokamax & Edge / Sentinel leak & Finite $-10^9$ causal sentinel leaks into output logits & Exec.\ counterex. \\
KDA backward, Tokamax & Edge / Exp overflow & Base-two exponential overflows on boundary decay inputs & Exec.\ counterex. \\
\bottomrule
\end{tabular}}%
\usebox{\tblbox}\par\vspace{1pt}%
\parbox{\wd\tblbox}{\raggedright\footnotesize
These 5 bug families supplement the 7 in Table~\ref{tab:defect_families}. Together with the remaining bugs in Qwix quantization scaling, MegaBlocks grouped matmul, and stacked ragged paged attention, the 39 Workflow~2 violations in Table~\ref{tab:oss_partition} comprise 27 core bugs and 12 edge-case or contract violations; Workflow~1 separately catches safety violations.}

\evaltablebreak

\caption{Precision-Gate Sanity Checks and Ablation Across 156 Proofs}
\label{tab:prec_controls}
\setlength{\tabcolsep}{5.5pt}
\sbox{\tblbox}{%
\begin{tabular}{@{}l l >{\raggedright\arraybackslash}p{8.0cm} l@{}}
\toprule
\textbf{Kernel / Group} & \textbf{Repository} & \textbf{Triggered Rules / Breakdown} & \textbf{Verdict} \\
\midrule
\multicolumn{4}{@{}l}{\textbf{Known-Bad Precision Tests (9/9 Rejected in Lean~4)}} \\
Hyper-connection coeff.\ bwd & MaxText & Truncation-before-add, Loop truncation & Rejected \\
Linear-combine forward & MaxText & Loop truncation & Rejected \\
Latent ragged paged attention & Tokamax & Truncation-before-add, Narrow storage, Loop truncation & Rejected \\
Context-parallel RPA v3 & TPU Inference & Truncation-before-add, Loop truncation, Reduction floor & Rejected \\
Stacked ragged decode (full \& win., 2) & TPU Inference & Loop truncation, Reduction floor & Rejected \\
Stacked ragged prefill (full \& win., 2) & TPU Inference & Truncation-before-add (full), Loop truncation, Reduction floor & Rejected \\
Ragged paged attention v3 & TPU Inference & Truncation-before-add, Loop truncation, Reduction floor & Rejected \\
\midrule
\multicolumn{4}{@{}l}{\textbf{Known-Good Precision Tests (3/3 Passed in a New Lean~4 Process)}} \\
Hyper-connection coeff.\ fwd & MaxText & 4 equivalence \& precision theorems, standard axioms & Passed \\
Fused MoE router select & Tokamax & 3 equivalence \& precision theorems, standard axioms & Passed \\
KV-cache async copy & TPU Inference & 2 equivalence \& precision theorems, standard axioms & Passed \\
\midrule
\multicolumn{4}{@{}l}{\textbf{Ablation on All 156 Exact-$\mathbb{Q}$ Proofs}} \\
All 156 proofs & 6 OSS repos & 131 strict-\texttt{fp32}, 24 single-pass MXU, 1 loop truncation rejected & 155 proved$^*$ \\
\bottomrule
\end{tabular}}%
\usebox{\tblbox}\par\vspace{1pt}%
\parbox{\wd\tblbox}{\raggedright\footnotesize
Full and win.\ denote full-context and sliding-window ragged paged attention. $^*$MaxText hyper-connection coeff.\ backward is rejected for truncating an \texttt{fp32} accumulator to \texttt{bf16} inside a reduction loop; post-apply backward rounds to \texttt{bf16} only once at exit to match the JAX reference output, so exempting that exit-only cast leaves 155 proved kernels (131 strict-\texttt{fp32} and 24 single-pass MXU).}
\end{table}

%% file: arxiv_google.bbl
\begin{thebibliography}{00}\footnotesize\sloppy

\bibitem{pallas2024}
The JAX Authors, ``Pallas: a JAX kernel language,'' JAX Documentation, 2024. Available: \url{https://docs.jax.dev/en/latest/pallas/index.html}

\bibitem{dao2022flashattention}
T. Dao, D. Y. Fu, S. Ermon, A. Rudra, and C. R{\'e}, ``FlashAttention: Fast and memory-efficient exact attention with IO-awareness,'' in \emph{Advances in Neural Information Processing Systems (NeurIPS)}, vol. 35, pp. 16344--16359, 2022.

\bibitem{gale2023megablocks}
T. Gale, D. Narayanan, C. Young, and M. Zaharia, ``MegaBlocks: Efficient sparse training with mixture-of-experts,'' in \emph{Proc. MLSys}, vol. 5, 2023.

\bibitem{shazeer2017moe}
N. Shazeer, A. Mirhoseini, K. Maziarz, A. Davis, Q. V. Le, G. E. Hinton, and J. Dean, ``Outrageously large neural networks: The sparsely-gated mixture-of-experts layer,'' in \emph{Proc. ICLR}, 2017.

\bibitem{abdolrashidi2021aqt}
A. Abdolrashidi \emph{et al.}, ``Pareto-optimal quantized ResNet is mostly 4-bit,'' in \emph{Proc. CVPRW}, pp. 3085--3093, 2021.

\bibitem{qwix2024}
D. Liu, J. Shin, \emph{et al.}, ``Qwix: A quantization library for JAX,'' GitHub repository, 2024. Available: \url{https://github.com/google/qwix}

\bibitem{wang2026efficient}
Z. Wang, Y. Duan, T. Chen, D. Koo, S. Liu, W. Zhang, C. He, and L. Liu, ``Efficient quantization training with stochastic rounding via structured subspace randomness,'' arXiv:2610.36587, 2026.

\bibitem{ouyang2025kernelbench}
A. Ouyang \emph{et al.}, ``KernelBench: Can LLMs write efficient GPU kernels?'' in \emph{Proc. ICML}, vol. 267, 2025.

\bibitem{tschand2026jaxbench}
A. Tschand \emph{et al.}, ``JAXBench: Benchmarking autonomous TPU kernel optimization,'' arXiv:2607.20466, 2026.

\bibitem{demoura2021lean4}
L. de Moura and S. Ullrich, ``The Lean 4 theorem prover and programming language,'' in \emph{CADE 28}, LNCS, vol. 12699, pp. 625--635, 2021.

\bibitem{gpuverify2012}
A. Betts, N. Chong, A. F. Donaldson, S. Qadeer, and P. Thomson, ``GPUVerify: A verifier for GPU kernels,'' in \emph{Proc. OOPSLA}, pp. 113--132, 2012.

\bibitem{blom2017vercors}
S. Blom, S. Darabi, M. Huisman, and W. Oortwijn, ``The VerCors tool set: Verification of parallel and concurrent software,'' in \emph{IFM}, LNCS, vol. 10510, pp. 102--110, 2017.

\bibitem{cogumbreiro2021faial}
T. Cogumbreiro \emph{et al.}, ``Checking data-race freedom of GPU kernels, compositionally,'' in \emph{CAV}, LNCS, vol. 12759, pp. 403--426, 2021.

\bibitem{chatterjee2025proofwright}
B. Chatterjee \emph{et al.}, ``ProofWright: Towards agentic formal verification of CUDA,'' arXiv:2511.12294, 2025.

\bibitem{lark2026}
Z. Zhang \emph{et al.}, ``LARK: Lean-assisted reasoning for LLM-generated GPU kernels,'' arXiv:2611.02028, 2026.

\bibitem{jouppi2023tpuv4}
N. P. Jouppi \emph{et al.}, ``TPU v4: An optically reconfigurable supercomputer for machine learning with hardware support for embeddings,'' in \emph{Proc. ISCA}, 2023.

\bibitem{kalamkar2019bfloat16}
D. Kalamkar \emph{et al.}, ``A study of BFLOAT16 for deep learning training,'' arXiv:1905.12322, 2019.

\bibitem{lattner2021mlir}
C. Lattner \emph{et al.}, ``MLIR: Scaling compiler infrastructure for domain specific computation,'' in \emph{Proc. CGO}, pp. 2--14, 2021.

\bibitem{stablehlo}
OpenXLA Project, ``StableHLO,'' GitHub repository. Available: \url{https://github.com/openxla/stablehlo}

\bibitem{jax2018}
J. Bradbury \emph{et al.}, ``JAX: composable transformations of Python+NumPy programs,'' GitHub repository, 2018. Available: \url{https://github.com/jax-ml/jax}

\bibitem{maxtext}
Google Cloud AI Hypercomputer, ``MaxText: A simple, performant and scalable JAX LLM,'' GitHub repository. Available: \url{https://github.com/AI-Hypercomputer/maxtext}

\bibitem{tokamax}
OpenXLA Project, ``Tokamax: A GPU and TPU kernel library,'' GitHub repository. Available: \url{https://github.com/openxla/tokamax}

\bibitem{kwon2023vllm}
W. Kwon, Z. Li, S. Zhuang, Y. Sheng, L. Zheng, C. H. Yu, J. E. Gonzalez, H. Zhang, and I. Stoica, ``Efficient memory management for large language model serving with PagedAttention,'' in \emph{Proc. SOSP}, pp. 611--626, 2023.

\bibitem{tpuinference}
vLLM Project, ``tpu-inference: TPU inference for vLLM, with unified JAX and PyTorch support,'' GitHub repository, 2026. Available: \url{https://github.com/vllm-project/tpu-inference}

\bibitem{browne2026proving}
A. Browne, E. Lee, and C. Salvi, ``Proving LLM-generated GPU kernels correct and safe: Floating-point verification in Lean and VerCors,'' arXiv:2610.24548, 2026.

\bibitem{koska2026ptx}
L. Koska, T. Koska, and B. Koska, ``Formalizing PTX in Lean to prove GPU kernel correctness,'' arXiv:2611.04447, 2026.

\bibitem{jouppi2017tpuv1}
N. P. Jouppi \emph{et al.}, ``In-datacenter performance analysis of a tensor processing unit,'' in \emph{Proc. ISCA}, pp. 1--12, 2017.

\bibitem{jouppi2020cacm}
N. P. Jouppi \emph{et al.}, ``A domain-specific supercomputer for training deep neural networks,'' \emph{CACM}, vol. 63, no. 7, pp. 67--78, 2020.

\bibitem{cano2026xla}
I. Cano \emph{et al.}, ``XLA from the trenches: Correctness on TPU workloads at scale,'' arXiv:2611.00624, 2026.

\bibitem{flocq2011}
S. Boldo and G. Melquiond, ``Flocq: A unified library for proving floating-point algorithms in Coq,'' in \emph{Proc. ARITH}, pp. 243--252, 2011.

\bibitem{dedinechin2011gappa}
F. de Dinechin, C. Lauter, and G. Melquiond, ``Certifying the floating-point implementation of an elementary function using Gappa,'' \emph{IEEE Trans. Computers}, vol. 60, no. 2, pp. 242--253, 2011.

\bibitem{solovyev2018fptaylor}
A. Solovyev \emph{et al.}, ``Rigorous estimation of floating-point round-off errors with symbolic Taylor expansions,'' \emph{ACM TOPLAS}, vol. 41, no. 1, pp. 2:1--2:39, 2018.

\bibitem{fasi2021numerical}
M. Fasi, N. J. Higham, M. Mikaitis, and S. Pranesh, ``Numerical behavior of NVIDIA tensor cores,'' \emph{PeerJ Computer Science}, vol. 7, e330, 2021.

\bibitem{leroy2009compcert}
X. Leroy, ``Formal verification of a realistic compiler,'' \emph{CACM}, vol. 52, no. 7, pp. 107--115, 2009.

\bibitem{lopes2021alive2}
N. P. Lopes \emph{et al.}, ``Alive2: Bounded translation validation for LLVM,'' in \emph{Proc. PLDI}, pp. 65--79, 2021.

\bibitem{bang2022mlirtv}
S. Bang \emph{et al.}, ``SMT-based translation validation for machine learning compiler,'' in \emph{CAV}, LNCS, vol. 13372, pp. 386--407, 2022.

\bibitem{yang2026tensorrace}
G. Yang, Y. Rong, W. Qiang, and R. Gu, ``TensorRace: Verifying data-race freedom of modern GPU kernels,'' arXiv:2612.03145, 2026.

\bibitem{driscoll2026volta}
B. Driscoll, K. Dubey, A. Wei, N. Kayal, R. Sharma, and A. Aiken, ``Equivalence checking of ML GPU kernels,'' \emph{Proc. ACM Program. Lang.}, vol. 10, no. OOPSLA2, pp. 652--680, 2026.

\bibitem{wu2026sentryward}
M. Wu \emph{et al.}, ``SentryWard: Formal verification of warp-specialized GPU kernels,'' arXiv:2611.33817, 2026.

\bibitem{qiang2026tensorlean}
W. Qiang, G. Yang, Y. Rong, and R. Gu, ``TensorLean: Formal verification of production GPU kernels,'' arXiv:2612.05654, 2026.

\bibitem{bhat2024peephole}
S. Bhat, A. Keizer, C. Hughes, A. Goens, and T. Grosser, ``Verifying peephole rewriting in SSA compiler IRs,'' in \emph{Proc. ITP}, LIPIcs, vol. 309, art. 9, 2024.

\bibitem{jia2019taso}
Z. Jia, O. Padon, J. Thomas, T. Warszawski, M. Zaharia, and A. Aiken, ``TASO: Optimizing deep learning computation with automatic generation of graph substitutions,'' in \emph{Proc. SOSP}, pp. 47--62, 2019.

\bibitem{arora2025tensorright}
J. Arora \emph{et al.}, ``TensorRight: Automated verification of tensor graph rewrites,'' \emph{Proc. ACM Program. Lang.}, vol. 9, no. POPL, pp. 832--863, 2025.

\bibitem{ikarashi2022exo}
Y. Ikarashi, G. L. Bernstein, A. Reinking, H. Genc, and J. Ragan-Kelley, ``Exocompilation for productive programming of hardware accelerators,'' in \emph{Proc. PLDI}, pp. 703--718, 2022.

\bibitem{liu2022atl}
A. Liu, G. L. Bernstein, A. Chlipala, and J. Ragan-Kelley, ``Verified tensor-program optimization via high-level scheduling rewrites,'' \emph{Proc. ACM Program. Lang.}, vol. 6, no. POPL, pp. 1--28, 2022.

\end{thebibliography}
